\documentclass[11pt,a4paper]{article}

\usepackage[T1]{fontenc}
\usepackage[utf8]{inputenc}
\usepackage{lmodern}
\usepackage[margin=1in]{geometry}
\usepackage{microtype}
\usepackage{amsmath,amssymb,amsfonts,mathtools}
\usepackage{graphicx}
\usepackage{xcolor}
\usepackage{float}
\usepackage{placeins}
\usepackage{booktabs}
\usepackage{makecell}
\usepackage{multirow}
\usepackage{enumitem}
\usepackage{verbatim}
\usepackage{textcomp}
\usepackage{titlesec}
\usepackage[numbers,sort&compress]{natbib}
\usepackage{tikz}
\usetikzlibrary{arrows.meta,positioning,fit,backgrounds,calc,shapes.geometric}
\usepackage[hidelinks]{hyperref}

\titleformat{\paragraph}[runin]{\normalfont\normalsize\itshape}{\theparagraph.}{6pt}{}[.\hspace*{.5em}]
\titlespacing*{\paragraph}{0pt}{1.2ex plus 0.5ex}{0pt}

\newcommand{\orcid}[1]{\href{https://orcid.org/#1}{\raisebox{-0.2ex}{\includegraphics[height=1.1em]{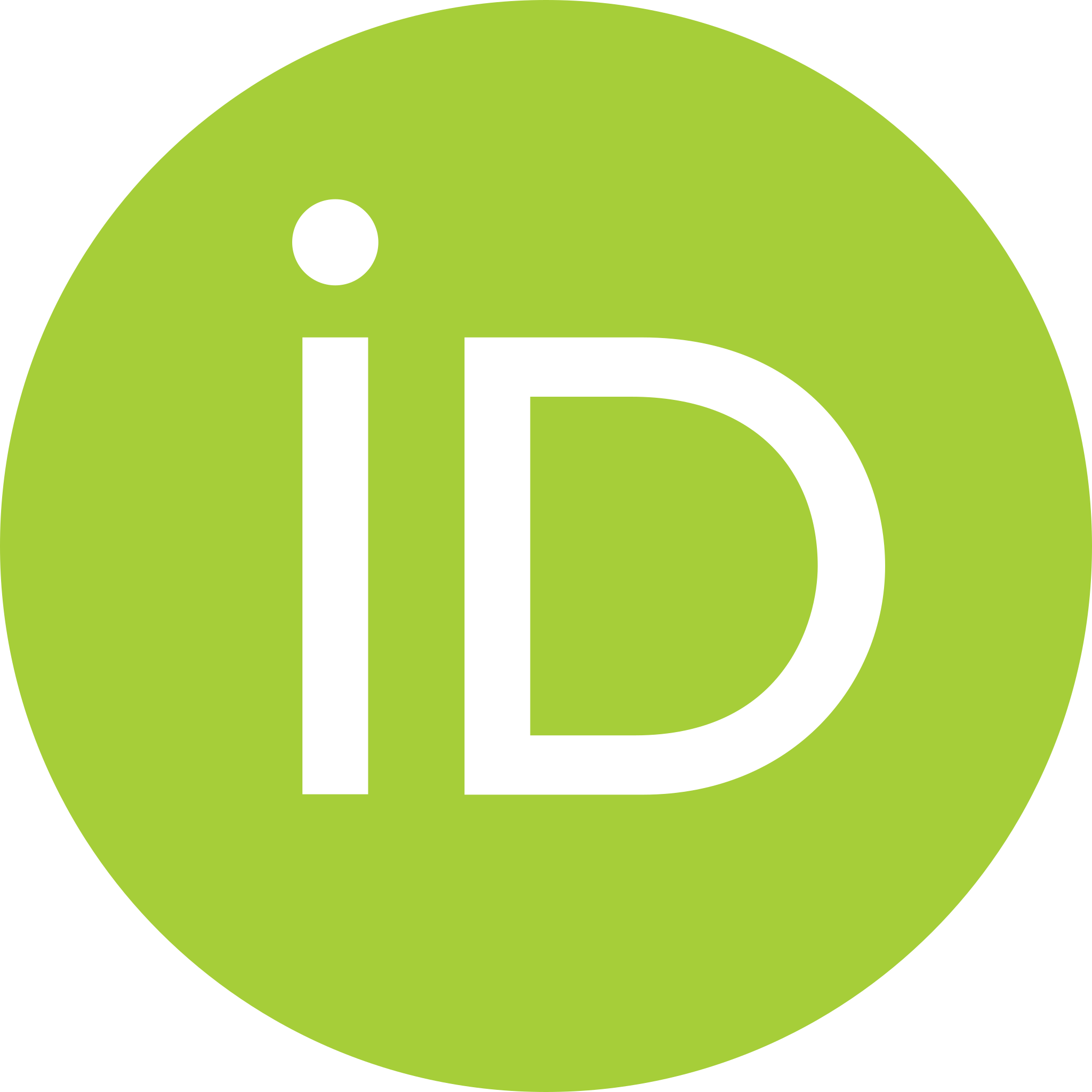}}}}

\newsavebox{\fitbox}
\newcommand{\fitEq}[1]{%
  \sbox{\fitbox}{$\displaystyle #1$}%
  \ifdim\wd\fitbox>\linewidth
    \resizebox{\linewidth}{!}{\usebox{\fitbox}}%
  \else
    \usebox{\fitbox}%
  \fi
}

\begin{document}

\title{ChemWind-GNN: A Physics-Informed Graph Neural Network\\ for Joint PM$_{2.5}$ and O$_3$ Forecasting}

\author{
  Douaa Elagrari\thanks{Corresponding author: \texttt{douaa.elagrari@ensia.edu.dz}}\,\orcid{0009-0008-4945-4472},\;
  Zineb Bouaziz\thanks{\texttt{zineb.bouaziz@ensia.edu.dz}}\,\orcid{0009-0001-4173-9966},\;
  Seif Eddine Bouziane\thanks{\texttt{seifeddine.bouziane@ensia.edu.dz}}\,\orcid{0000-0001-5244-1324}\\[4pt]
  \small National School of Artificial Intelligence (ENSIA), Sidi Abdellah Campus, Algiers, Algeria
}
\date{}

\maketitle

\begin{abstract}
Accurate short-term forecasting of particulate matter (PM$_{2.5}$) and ground-level ozone (O$_{3}$) is essential for effective air-quality management, yet PM$_{2.5}$--O$_{3}$ dynamics are governed by tightly coupled transport and photochemical processes that most forecasting models leave implicit and unverified. We propose ChemWind-GNN, a physics-guided, chemistry-aware graph neural network (GNN) for joint PM$_{2.5}$ and O$_{3}$ forecasting that makes these mechanisms explicit and testable. The framework combines a dynamic wind-directed graph for atmospheric transport, a cross-species attention operator for PM$_{2.5}$--O$_{3}$ coupling, and a physics-informed objective enforcing consistency with atmospheric dynamics. Crucially, we introduce a counterfactual intervention framework that perturbs wind transport and cross-species coupling in the trained model to establish, rather than assume, causal reliance on these mechanisms. Across two geographically distinct regions of the KnowAir-V2 dataset, ChemWind-GNN achieves competitive forecasting and event-detection accuracy, with the interventions providing direct, quantitative evidence that this reliance is causal, not merely correlational.
\end{abstract}


\section{Introduction}\label{sec:intro}

Ambient fine particulate matter (PM\textsubscript{2.5}) and ground-level ozone (O\textsubscript{3}) are among the air pollutants most strongly associated with premature mortality, cardiovascular and respiratory diseases, and substantial economic and environmental impacts \citep{cohen2017gbd,gbd2020risk}. Accurate short-term forecasting of these pollutants is therefore essential for air-quality management, enabling early-warning systems, emission-control strategies, and timely public-health interventions.

Forecasting PM\textsubscript{2.5} and O\textsubscript{3}, however, remains fundamentally challenging because atmospheric pollution is governed by highly coupled spatio-temporal processes involving transport, meteorology, and chemistry. These pollutants are not independent \citep{lyu2024cooccur,wang2024copollution}. Ozone is produced through photochemical reactions involving nitrogen oxides and volatile organic compounds under solar radiation, while a substantial fraction of PM\textsubscript{2.5} is secondary, originating from related oxidative pathways governed by many of the same atmospheric conditions \citep{seinfeld2016atmospheric,jacob1999introduction}. Consequently, PM\textsubscript{2.5} and O\textsubscript{3} are intrinsically coupled through both chemistry and transport, and joint exceedance episodes remain a recurring feature of polluted regions. Joint forecasting is therefore not only scientifically meaningful but also operationally valuable, yet most existing forecasting systems continue to model individual pollutants independently.

Recent advances in graph neural networks (GNNs) have established graph-based learning as the dominant paradigm for spatio-temporal air-quality forecasting by representing monitoring stations as spatial graphs and explicitly modeling pollutant transport between locations \citep{zhou2021ddstgcn}. In particular, dynamic wind-directed graphs have improved the representation of atmospheric transport by incorporating wind direction into graph construction \citep{gu2025fusion}, while physics-informed approaches have integrated atmospheric knowledge through differential-equation formulations or physics-based training objectives \citep{tian2025airdualode}. Such efforts belong to the broader movement in scientific machine learning that embeds physical knowledge into data-driven models, ranging from physics-informed neural networks \citep{raissi2019pinn} to the wider family of physics-informed and hybrid learning approaches \citep{karniadakis2021piml,willard2022survey}; our work draws on this perspective without casting the forecaster as a PDE solver. Together, these developments have substantially improved forecasting accuracy while increasing the physical plausibility of learned spatio-temporal representations. Despite this progress, two fundamental limitations remain.

First, existing methods only partially integrate the mechanisms governing atmospheric pollution. Wind-driven transport, explicit inter-pollutant interactions, and physics-informed objectives have largely been developed independently. Wind-directed graph models primarily focus on transport, joint forecasting models generally capture pollutant interactions through shared representations rather than explicit coupling, and physics-informed methods typically incorporate transport constraints without modeling reactive cross-species relationships. As a result, current approaches provide only a partial representation of the coupled processes underlying PM\textsubscript{2.5} and O\textsubscript{3} dynamics.

Second, and more fundamentally, the evaluation of physics-informed forecasting models remains predominantly observational. Existing studies typically justify physical consistency through improvements in predictive accuracy, attention visualization, or feature-importance analyses \citep{lu2025airpcm,hettige2024airphynet}. Although informative, these approaches only describe associations learned by the model; they do not establish whether the encoded physical mechanisms genuinely influence its predictions. A high-capacity forecasting model may therefore achieve excellent predictive performance while relying primarily on statistical shortcuts, such as temporal persistence, station-specific biases, or recurring diurnal cycles, rather than on the atmospheric processes it was explicitly designed to represent. For environmental forecasting systems intended to support operational decision-making, predictive accuracy alone is therefore insufficient. Equally important is demonstrating that model predictions meaningfully depend on the physical mechanisms they claim to encode.

Motivated by these limitations, we propose ChemWind-GNN, a physics-informed graph neural network for joint PM\textsubscript{2.5} and O\textsubscript{3} forecasting. The framework combines a dynamic wind-directed graph for atmospheric transport, an explicit cross-species attention mechanism for PM\textsubscript{2.5}--O\textsubscript{3} interactions, and a physics-informed objective that encourages consistency with atmospheric dynamics and domain knowledge. Crucially, these mechanisms remain as dedicated, modular components that can be independently interrogated after training. The wind-directed graph and cross-species attention operator can therefore be perturbed separately, enabling controlled counterfactual interventions to quantify the model's reliance on transport and pollutant coupling. This moves beyond conventional interpretability toward direct intervention-based validation of the mechanisms encoded by the model. We stress that these interventions probe the trained model, not the atmosphere: they assess whether its learned representations behave consistently with expected transport and chemistry under controlled perturbation, without making claims of causal inference or discovery about atmospheric processes.

\section{Related work}\label{sec:related}
We review the literature through the three principal modelling challenges that underpin data-driven air quality forecasting: representing \emph{spatial transport} between monitoring stations, incorporating the underlying \emph{physical and chemical processes} governing pollutant dynamics, and assessing whether learned predictions genuinely rely on these mechanisms through \emph{interpretation and validation}. Rather than categorising studies by model architecture, this taxonomy emphasises the environmental processes and modelling assumptions that distinguish existing approaches. Table~\ref{tab:related} summarises these three research themes and highlights the specific limitations addressed by our framework before we synthesise the resulting research gap.
\begin{table}[t]\centering
\caption{Positioning against prior families. The final column is the limitation our design addresses.}
\label{tab:related}
\footnotesize
\renewcommand{\arraystretch}{1.25}
\setlength{\tabcolsep}{5pt}
\begin{tabular}{@{}>{\raggedright\arraybackslash}p{2.4cm}>{\raggedright\arraybackslash}p{4.6cm}>{\raggedright\arraybackslash}p{4.0cm}>{\raggedright\arraybackslash}p{3.8cm}@{}}
\toprule
\textbf{Family} & \textbf{Representative work} & \textbf{What they do} & \textbf{Limitation we address}\\
\midrule
\textit{Spatial transport modelling} & PM2.5-GNN \citep{wang2020pm25gnn}, HighAir \citep{xu2021highair}, DD-STGCN \citep{zhou2021ddstgcn}, DP-DDGCN \citep{xiao2022dpddgcn}, DGN-AEA \citep{xu2023dgnaea}, MGGNN \citep{kim2023mggnn}, WDDSTG-Net \citep{wang2024wddstg}, DG-GNN \citep{zhao2025dggnn}, wind-fusion GNN \citep{gu2025fusion} & static, dynamic, and wind-directed graphs that route information between stations & mostly single-pollutant; graph not jointly coupled to chemistry; transport asserted by accuracy, not tested by intervention\\
\addlinespace[6pt]
\textit{Physical \& chemical process modelling} & AirPhyNet \citep{hettige2024airphynet}, Air-DualODE \citep{tian2025airdualode}, joint DCRNN \citep{wang2022dcrnn}, knowledge/PINN estimators \citep{li2023knowledge,ren2025convtrans}, joint graphs \citep{chen2024aamgcrn,liu2026rbg} & physics-informed transport terms and explicit/implicit cross-pollutant interactions & physics targets one non-reacting species, or coupling lives in the loss/shared weights---not an explicit, removable operator\\
\addlinespace[6pt]
\textit{Interpretation \& mechanism validation} & attention/attribution (SHAP), AirPCM \citep{lu2025airpcm} & read attention or feature importance as evidence of mechanism use & observational only---characterises associations, never tests dependence by intervention\\
\bottomrule
\end{tabular}
\renewcommand{\arraystretch}{1}
\end{table}

\subsection{Spatial transport modelling}\label{sec:rw-spatial}
Representing pollutant transport between monitoring stations is a central challenge in data-driven air-quality forecasting. The evolution of graph-based forecasting models reflects a progressive shift from static geographic representations toward dynamic, meteorologically informed graphs that more closely approximate atmospheric advection. Early graph neural networks assumed that spatial relationships remained fixed over time. Representative examples include PM2.5-GNN \citep{wang2020pm25gnn}, which constructed a static graph from geographical proximity and transport-related priors for nationwide PM\textsubscript{2.5} forecasting, and HighAir \citep{xu2021highair}, which introduced a hierarchical city--station graph while modulating edge strengths using wind conditions. Although these approaches demonstrated the benefits of graph learning over purely temporal models, their spatial structures remained largely static and therefore could not fully capture the transient nature of atmospheric transport.

Subsequent research recognised that pollutant dispersion is inherently directional and time dependent, motivating dynamic wind-driven graph construction. Rather than relying solely on geographical distance, DD-STGCN \citep{zhou2021ddstgcn} introduced a directed graph based on wind-field diffusion distance, demonstrating consistent improvements for multi-horizon PM\textsubscript{2.5} forecasting. This idea was further developed through dual-path directed graphs that separately model incoming and outgoing pollutant transport \citep{xiao2022dpddgcn}, adaptive advection-aware edge representations \citep{xu2023dgnaea}, and multi-gated architectures incorporating wind direction into graph message passing \citep{kim2023mggnn}. More recent studies reconstruct the graph directly from the evolving wind field at each forecasting step, enabling finer representation of atmospheric transport for both PM\textsubscript{2.5} \citep{zhao2025dggnn,gu2025fusion} and ozone forecasting \citep{wang2024wddstg}. Collectively, these developments establish wind-directed dynamic graphs as the current state of the art for modelling spatial transport in graph-based air-quality forecasting.

Despite these advances, existing transport models remain primarily designed for single-pollutant prediction \citep{velez2026adaptive}: wind-driven graphs generally omit explicit interactions between chemically coupled pollutants, and their physical role is typically supported only through predictive improvements.

\subsection{Physical and chemical process modelling}\label{sec:rw-phys}
Beyond spatial transport, an increasing body of work seeks to incorporate knowledge of the physical and chemical processes governing pollutant evolution into deep learning models. Whereas purely data-driven forecasters learn spatio-temporal dependencies directly from observations \citep{abirami2023probabilistic}, a growing hybrid literature increasingly couples such physical knowledge with deep learning while retaining the computational efficiency that makes these models attractive for operational forecasting \citep{willard2022survey}. Within this hybrid setting, approaches generally follow two complementary directions: embedding atmospheric transport physics into the learning process and explicitly modelling interactions between multiple pollutants.

Physics-guided models introduce physical constraints inspired by the advection--diffusion process. AirPhyNet \citep{hettige2024airphynet} represents atmospheric transport through differential-equation networks defined on station graphs, while Air-DualODE \citep{tian2025airdualode} combines physics-based and data-driven neural ordinary differential equations to account for emissions and other source terms neglected by pure transport models. More broadly, recent reviews argue that graph neural networks and Transformers increasingly approximate components of the atmospheric advection--diffusion--reaction system rather than relying solely on purely statistical learning \citep{yagnik2026review}. Nevertheless, these approaches predominantly focus on transport and generally target a single pollutant, leaving chemically reactive interactions largely unexplored.

A complementary research direction addresses chemistry through joint multi-pollutant forecasting. Diffusion-convolutional recurrent networks \citep{wang2022dcrnn}, knowledge-informed neural networks \citep{li2023knowledge}, convolutional--Transformer hybrids \citep{ren2025convtrans}, adaptive graph recurrent models \citep{chen2024aamgcrn}, and attention-based collaborative predictors \citep{liu2026rbg} all exploit statistical dependencies between PM\textsubscript{2.5} and O\textsubscript{3}. These studies consistently demonstrate that modelling multiple pollutants together improves predictive accuracy relative to independent forecasting.

Despite this progress, existing approaches remain divided between transport-oriented and chemistry-oriented modelling. Physics-guided architectures generally neglect explicit inter-pollutant interactions, whereas joint forecasting models typically encode pollutant coupling implicitly through shared latent representations or auxiliary loss functions. Consequently, the learned chemical relationships remain difficult to isolate, interpret, or experimentally evaluate, an entanglement that follows directly from distributing transport, chemistry, and temporal dynamics across shared hidden features.

\subsection{Model interpretation and mechanism validation}\label{sec:rw-valid}
As graph neural networks become increasingly complex, understanding whether their predictions genuinely reflect meaningful environmental mechanisms has emerged as an important research direction. Existing interpretation methods can be broadly grouped into three levels of analysis: intrinsic attention visualisation, post-hoc attribution, and causality-inspired model design.

The first two levels remain predominantly observational. Attention maps, feature importance measures, SHAP analyses, permutation importance, and related attribution techniques identify which inputs are associated with a prediction, often highlighting influential meteorological variables, neighbouring stations, or historical observations. Although these methods improve model transparency, they do not establish whether the identified mechanisms are actually necessary for the resulting forecast.

More recent work has begun incorporating causal ideas directly into forecasting architectures. AirPCM \citep{lu2025airpcm}, for example, introduces causal-masked attention to model time-lagged interactions between meteorological variables and pollutants across multiple regions. Nevertheless, these approaches continue to infer mechanism importance from learned representations without experimentally manipulating the encoded processes themselves.

Our work adopts a complementary perspective, directly intervening on the encoded mechanisms rather than only observing attention weights \citep{jain2019attention} or feature importance \citep{wiegreffe2019attnnot}. Probing a model by perturbing an input or component and observing the resulting change in its output is closely related to established ideas in interpretable machine learning \citep{molnar2022interpretable} and, in particular, to counterfactual explanation \citep{wachter2017counterfactual}; as in that literature, these manipulations characterise the behaviour of the trained model rather than establishing causal relationships in the underlying system. No prior work applies such intervention-based validation to jointly physics- and chemistry-informed graph neural networks for air-quality forecasting.

\subsection{Research gap and contributions}\label{sec:rw-gap}
Existing models integrate wind-driven transport, physics-guided learning, and joint multi-pollutant prediction only partially and without an explicit, interpretable representation of inter-pollutant coupling; and they assess the encoded mechanisms observationally rather than by directly evaluating their influence on predictions. To address these gaps, this work makes the following contributions:
\begin{enumerate}
\item We propose a unified physics- and chemistry-informed graph neural network that combines a dynamic wind-directed graph, an explicit cross-species attention mechanism, and a soft physics objective for joint PM\textsubscript{2.5}--O\textsubscript{3} forecasting. Transport and chemistry are kept as explicit, modular architectural components rather than being entangled within distributed latent features, so both mechanisms remain interrogable after training.
\item Exploiting this modularity, we introduce an intervention-based validation framework that perturbs each mechanism in isolation, leaving the rest of the trained network unchanged to test whether, and by how much, the forecast depends on transport and on chemical interaction, providing evidence that the learned representations behave consistently with expected atmospheric processes under controlled interventions.
\item We complement the intervention study with multiple interpretability analyses, including coupling visualisation, graph analysis, permutation importance, and gradient saliency, providing a comprehensive assessment of the learned environmental representations.
\end{enumerate}

\section{Methodology}\label{sec:methodology}
This section describes the data, study design, and forecasting framework underpinning the proposed approach. It introduces the study regions and input data, presents the overall system architecture, and then details the spatial, chemical, temporal, and physics-informed components of the model before describing the experimental evaluation.

\subsection{Data and study regions}\label{sec:data}
We evaluate the proposed framework using KnowAir-V2, an extension of the publicly available KnowAir benchmark introduced by \citet{wang2020pm25gnn}. The dataset combines hourly air-quality observations from ground monitoring stations with co-located ERA5 reanalysis variables describing meteorological conditions, including atmospheric thermodynamics, boundary-layer dynamics, radiation, precipitation, and horizontal wind components. KnowAir-V2 further augments the original benchmark with hourly O\textsubscript{3} measurements, making it one of the few publicly available datasets that supports joint PM\textsubscript{2.5}--O\textsubscript{3} forecasting while providing the meteorological information required to construct dynamic wind-directed transport graphs. Its combination of dense spatial coverage, multi-pollutant observations, and physically relevant meteorological variables makes it particularly well suited for evaluating transport- and chemistry-aware forecasting models. Table~\ref{tab:features} summarises the variables used in this study together with their physical interpretation.

\begin{figure}[H]\centering\includegraphics[width=\linewidth,height=7cm,keepaspectratio]{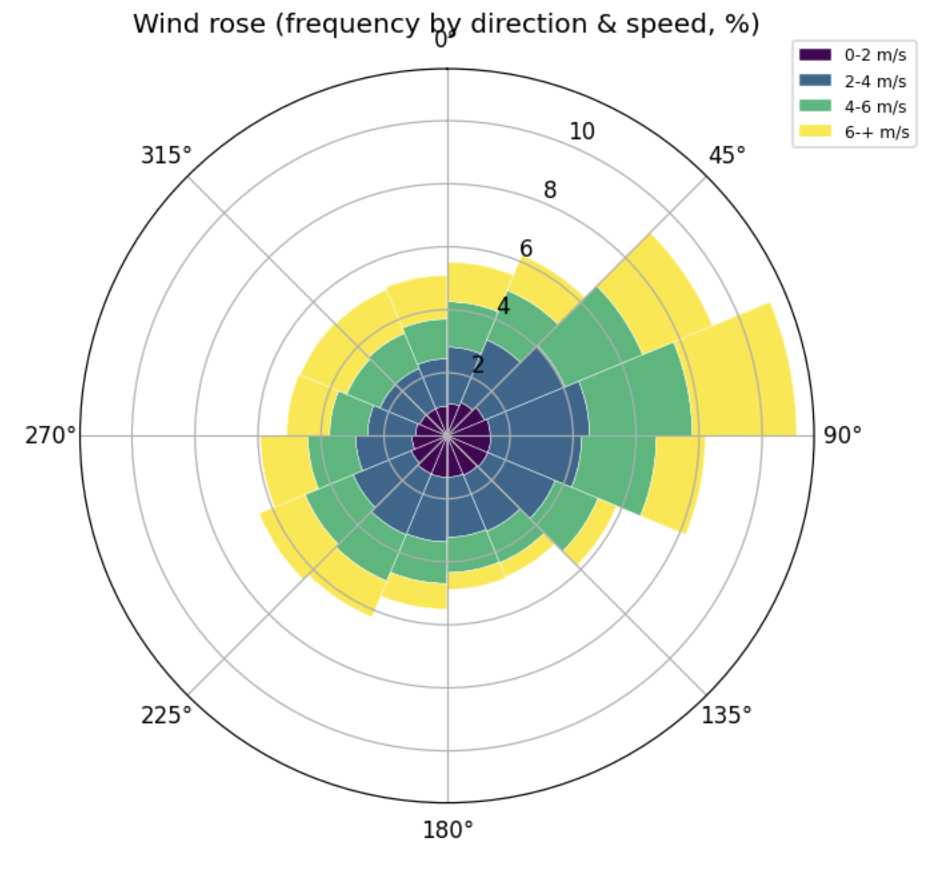}
\caption{Wind-direction distribution in the study region, showing dominant northeast--east flow. This anisotropy motivates a directed, rather than symmetric, transport graph.}\label{fig:windrose}\end{figure}

As Fig.~\ref{fig:windrose} shows, wind directions in the study region are far from uniform: they are concentrated mainly in the northeast--east sector rather than spreading isotropically. This anisotropy is the empirical basis for representing atmospheric transport with a directed wind graph rather than a symmetric distance-based graph.

We evaluate the proposed framework on two geographically and climatologically distinct regions of the KnowAir-V2 dataset: the Beijing--Tianjin--Hebei and surrounding areas (BTHSA) and the Yangtze River Delta (YRD). Rather than pooling all monitoring stations into a single graph, each region is modelled independently to evaluate the proposed framework under contrasting atmospheric and pollution regimes.

Within each region, we retain the 100 monitoring stations with the highest local monitoring density. This selection provides a consistent graph size across regions while preserving dense spatial coverage for modelling inter-station interactions. All variables are used at their native hourly resolution.

Following the standard forecasting protocol for spatio-temporal air-quality prediction, the data are partitioned chronologically into training, validation, and test subsets using a 60\%/20\%/20\% split without shuffling, ensuring that every test observation occurs after all training observations and preventing temporal information leakage.

\begin{table}[t]\centering
\caption{Input variables used from KnowAir-V2, with typical range and role in the model.}
\label{tab:features}
\small
\renewcommand{\arraystretch}{1.25}
\setlength{\tabcolsep}{5pt}
\begin{tabular}{@{}>{\raggedright\arraybackslash}p{3.2cm}>{\raggedright\arraybackslash}p{3.6cm}>{\raggedright\arraybackslash}p{6.2cm}@{}}
\toprule
\textbf{Variable} & \textbf{Typ.\ range} & \textbf{Role in the model}\\
\midrule
PM\textsubscript{2.5} & \mbox{$0$--$500$\,$\mu$g\,m\textsuperscript{-3}} & Target species; also drives O\textsubscript{3} via coupling\\
\specialrule{0.3pt}{2pt}{2pt}
O\textsubscript{3} & \mbox{$0$--$300$\,$\mu$g\,m\textsuperscript{-3}} & Target species; photochemically radiation-linked\\
\specialrule{0.3pt}{2pt}{2pt}
Wind $u,v$ (100\,m) & \mbox{$-15$--$15$\,m\,s\textsuperscript{-1}} & Builds the directed transport graph $A^t$\\
\specialrule{0.3pt}{2pt}{2pt}
Shortwave rad.\ (\texttt{msdwswrf}) & \mbox{$0$--$1000$\,W\,m\textsuperscript{-2}} & Drives the ozone--radiation physics term\\
\specialrule{0.3pt}{2pt}{2pt}
Temp.\ (2\,m) & \mbox{$-20$--$40\,$\textdegree C} & Modulates chemistry and boundary layer\\
\specialrule{0.3pt}{2pt}{2pt}
Dew point (2\,m) & \mbox{$-25$--$25\,$\textdegree C} & Humidity proxy for secondary aerosol\\
\specialrule{0.3pt}{2pt}{2pt}
Boundary-layer ht. & \mbox{$0$--$3000$\,m} & Sets vertical dilution volume\\
\specialrule{0.3pt}{2pt}{2pt}
Surface pressure & \mbox{$950$--$1040$\,hPa} & Synoptic-state indicator\\
\specialrule{0.3pt}{2pt}{2pt}
Precipitation & \mbox{$0$--$50$\,mm} & Wet-removal (scavenging) driver\\
\specialrule{0.3pt}{2pt}{2pt}
Hour / day enc. & cyclic & Encodes the strong diurnal ozone cycle\\
\bottomrule
\end{tabular}
\renewcommand{\arraystretch}{1}
\end{table}

\subsection{System overview}\label{sec:overview}

\begin{figure}[t]\centering
\begin{tikzpicture}[
  font=\small,
  >={Latex[length=2mm]},
  box/.style={rounded corners=2pt, draw=black!70, line width=0.5pt, align=center,
              inner sep=4pt, minimum height=10mm, minimum width=20mm, fill=white},
  data/.style={box, fill=blue!6},
  spatial/.style={box, fill=teal!12},
  chem/.style={box, fill=orange!14},
  temporal/.style={box, fill=violet!12},
  loss/.style={box, fill=green!12, minimum width=52mm},
  interv/.style={box, draw=red!55!black, fill=red!6, dashed, minimum width=24mm},
  flow/.style={-{Latex[length=2mm]}, line width=0.8pt, black!78},
  fb/.style={-{Latex[length=1.8mm]}, line width=0.7pt, green!45!black, dashed},
  red/.style={-{Latex[length=2mm]}, line width=0.9pt, red!65!black},
  stage/.style={font=\footnotesize\bfseries},
  note/.style={align=center, font=\scriptsize},
]
\node[data] (in) {Inputs\\{\scriptsize concentrations,}\\{\scriptsize meteo, wind, time}};
\node[spatial, right=13mm of in]   (graph) {Wind-directed\\graph $A^t$};
\node[chem,    right=13mm of graph](attn)  {Cross-species\\attention};
\node[temporal,right=13mm of attn] (gru)   {GRU\\{\scriptsize + decoder}};
\node[box, fill=black!5, right=11mm of gru] (out) {Joint\\forecast\\$\hat{\mathbf x}^{\,t+1:t+\tau}$};
\draw[flow] (in) -- (graph);
\draw[flow] (graph) -- (attn);
\draw[flow] (attn) -- (gru);
\draw[flow] (gru) -- (out);
\node[note, text=teal!45!black, below=2mm of graph]
   (gnote) {rebuilt every timestep from\\the instantaneous wind field};
\node[note, text=orange!60!black, below=2mm of attn]
   (cnote) {learnable coupling\\operator $C\in\mathbb R^{K\times K}$};
\node[stage, below=1.5mm of in,  text=blue!45!black]   {Encode};
\node[stage, below=1.5mm of gru, text=violet!45!black] {Temporal};
\begin{scope}[shift={($(attn.north)+(0,7.5mm)$)}, scale=0.9]
  \node[font=\tiny] (pm) at (-0.7,0) {PM};
  \node[font=\tiny] (o3) at (0.7,0) {O$_3$};
  \draw[-{Latex[length=1.2mm]}, orange!70!black, line width=1.1pt] (pm) to[bend left=35] (o3);
  \draw[-{Latex[length=1.2mm]}, orange!40!black, line width=0.5pt] (o3) to[bend left=35] (pm);
\end{scope}
\node[interv, above=18mm of graph] (windint) {Intervention 1\\{\scriptsize wind rotation $\theta$}};
\node[interv, above=18mm of attn]  (chemint) {Intervention 2\\{\scriptsize coupling knock-out}};
\node[stage, text=red!60!black, above=3mm of windint.north east, anchor=south west, xshift=-8mm]
   {Counterfactual interventions (frozen model)};
\draw[red] (windint) -- (graph);
\draw[red] (chemint) -- (attn);
\draw[red, dashed] (chemint.east) -- ($(out.north)+(0,4mm)$) -- (out.north);
\node[loss, below=24mm of graph, xshift=13mm] (loss)
   {Physics-informed loss\\{\scriptsize advection--diffusion $+$ non-negativity $+$ O\textsubscript{3}--radiation}};
\node[stage, below=1.5mm of loss, text=green!40!black] {Training objective};
\draw[fb] (out.south) |- (loss.east);
\draw[fb] (loss.west) -| (in.south);
\begin{scope}[on background layer]
  \node[fit=(in),    draw=blue!25,  fill=blue!3,  rounded corners, inner sep=4pt] {};
  \node[fit=(graph), draw=teal!25,  fill=teal!3,  rounded corners, inner sep=4pt] {};
  \node[fit=(attn),  draw=orange!30,fill=orange!3,rounded corners, inner sep=4pt] {};
  \node[fit=(gru),   draw=violet!30,fill=violet!3,rounded corners, inner sep=4pt] {};
\end{scope}
\end{tikzpicture}
\caption{Overview of the proposed framework, featuring dynamic wind-directed graphs, cross-species attention, and GRU temporal modeling. The training is constrained by a physics-informed loss and evaluated via two counterfactual interventions.}\label{fig:architecture}
\end{figure}
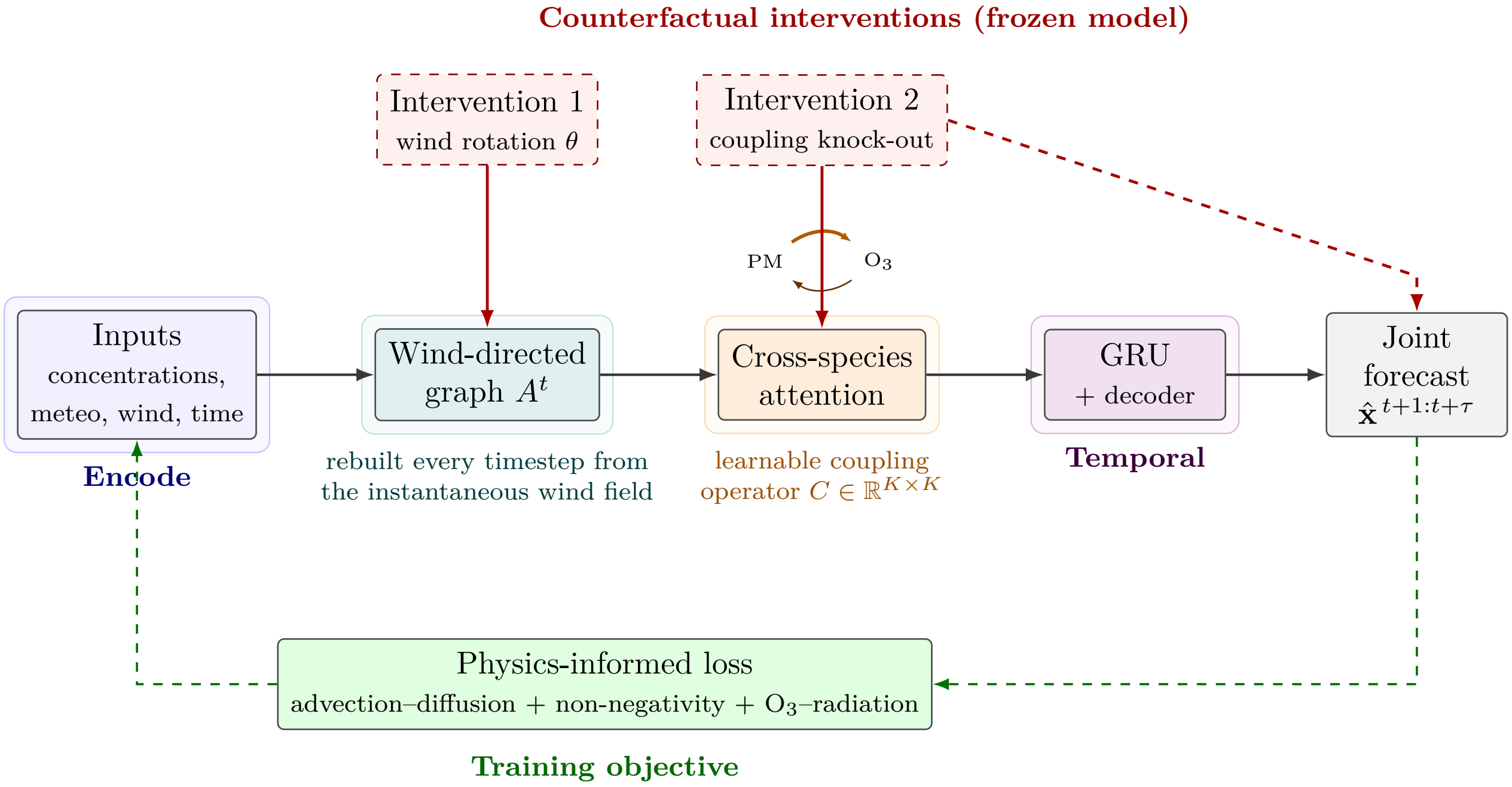

Figure~\ref{fig:architecture} provides an overview of the proposed framework, illustrating the forecasting pipeline, the physics-informed training objective, and the intervention-based validation strategy. The following subsections describe each component in detail.

\subsection{Forecasting framework}\label{sec:methods}

The proposed framework separates the forecasting problem into four complementary modelling tasks. At each forecasting step, every monitoring station is represented by its pollutant concentrations together with the associated meteorological observations. A directed spatial graph is constructed from the prevailing wind field, allowing information to propagate preferentially along physically plausible transport pathways between neighbouring stations. The resulting spatial representations are subsequently refined through an explicit cross-species attention mechanism that models interactions between PM\textsubscript{2.5} and O\textsubscript{3}. These representations are then processed by the temporal forecasting module to jointly predict future pollutant concentrations. During training, a physics-informed objective encourages consistency with simplified atmospheric transport and photochemical behaviour while preserving the flexibility of data-driven learning.

\subsubsection{Problem setup and notation}
Table~\ref{tab:notation} summarises the notation used throughout the remainder of this section.
\begin{table}[H]\centering
\caption{Summary of the main notation used throughout the methodology.}\label{tab:notation}
\setlength{\tabcolsep}{6pt}
\begin{tabular}{@{}ll@{}}\toprule
Symbol & Meaning \\\midrule
$N$ & Number of monitoring stations \\
$K=2$ & Species forecast jointly (PM\textsubscript{2.5}, O\textsubscript{3}) \\
$T_{\text{in}}=24$ & Length of the input history window (steps) \\
$\tau$ & Forecast horizon (steps ahead) \\
$d$ & Embedding (message-passing) dimension \\
$d_h$ & GRU hidden-state dimension \\
$L$ & Number of spatial message-passing layers \\\midrule
$\mathbf x^t$ & Observed concentrations at all stations at time $t$ \\
$\hat{\mathbf x}^{t+h}$ & Model forecast $h$ steps ahead \\
$\mathbf P_i$ & Node features at station $i$ (meteorology, time) \\
$\mathbf h^{(\ell)}_{i,k}$ & Hidden state of species $k$ at station $i$, layer $\ell$ \\\midrule
$d_{ij}$ & Distance between stations $i$ and $j$ \\
$\hat{\mathbf d}_{ij}$ & Unit direction pointing from $i$ to $j$ \\
$M_{ij}$ & $k$-nearest-neighbour mask ($1$ if $j$ near $i$) \\
$B$ & Static distance-based graph (wind-free) \\
$\mathbf w_i^t$ & Wind vector at station $i$, time $t$ \\
$D^t_{ij}$ & Wind-driven downwind edge weight (time-varying) \\
$A^t_{ij}$ & Hybrid adjacency used for message passing \\
$\alpha$ & Learnable weight of the wind term vs.\ base graph \\
$\lambda$ & Distance-decay length scale of the base graph \\
$f_\Theta,\ \Theta$ & Trainable network and its parameters \\
\bottomrule
\end{tabular}\end{table}

Consider a network of $N$ monitoring stations observing $K=2$ pollutants (PM\textsubscript{2.5} and O\textsubscript{3}). At each time step $t$, the pollutant concentrations are represented by $\mathbf{x}^t\in\mathbb{R}^{N\times K}$, together with station-level meteorological features $\mathbf{P}^t$. Given the previous $T_{\mathrm{in}}=24$ hourly observations, the objective is to jointly predict pollutant concentrations over the next $\tau$ forecasting steps for all stations.

Let $\mathbf{A}^t$ denote the wind-directed graph constructed at time $t$. The forecasting problem can then be written as
\begin{equation}
\hat{\mathbf{x}}^{t+1:t+\tau}
=
f_{\Theta}
\left(
\mathbf{x}^{t-T_{\mathrm{in}}+1:t},
\mathbf{P}^{t-T_{\mathrm{in}}+1:t},
\mathbf{A}^{t-T_{\mathrm{in}}+1:t}
\right)
\end{equation}
where $f_{\Theta}$ denotes the proposed graph neural network with trainable parameters $\Theta$.

\paragraph{Standardisation and windowing} Each species is $z$-scored using training-set statistics only (mean and
standard deviation computed on the training portion, applied to all splits) to preclude leakage;
predictions are mapped back to physical units before any physical-loss or metric evaluation, so that the
transport residual and all physical-consistency diagnostics are computed in
$\mu$g\,m\textsuperscript{-3}. Sliding windows of length $T_{\mathrm{in}}=24$ are generated with stride three over the chronological split of \S\ref{sec:data}.

\paragraph{Input embedding}
Each station--species pair is projected into a shared $d$-dimensional latent space through:
\begin{equation}
\mathbf h^{(0)}_{i,k}
=
\mathbf W_e
[
\tilde X_{i,k}
\Vert
\mathbf P_i
]
+
\mathbf b_e
\end{equation}
This embedding combines the standardised pollutant concentration with the associated meteorological features and serves as the initial representation for the subsequent spatial and temporal modelling stages.

\subsubsection{Wind-directed spatial representation}
\label{sec:windgraph}

Atmospheric transport is intrinsically directional: pollutants are preferentially advected along the prevailing wind rather than spreading uniformly between neighbouring monitoring stations. To represent this behaviour, we construct a dynamic directed graph whose connectivity combines stable geographical proximity with time-varying wind information. The resulting hybrid representation preserves local connectivity under weak-wind conditions while allowing transport pathways to adapt continuously to the evolving atmospheric flow.

\paragraph{Local neighbourhood graph}
Let $d_{ij}=\|\mathbf{x}_j-\mathbf{x}_i\|$ denote the geographical distance between stations $i$ and $j$, and let $\hat{\mathbf d}_{ij}$ be the corresponding unit vector pointing from station $i$ toward station $j$. A symmetric $k$-nearest-neighbour ($k$-NN) mask $M_{ij}\in\{0,1\}$ restricts each station to its $k$ closest neighbours, defining a sparse local graph that is shared by all subsequent adjacency constructions.

The corresponding static distance-based graph is
\begin{equation}
B_{ij}
=
\frac{
\exp(-d_{ij}/\lambda)\,M_{ij}
}{
\sum_{j'}
\exp(-d_{ij'}/\lambda)\,M_{ij'}
},
\label{eq:base}
\end{equation}
where $\lambda$ controls the spatial decay of the connectivity. This graph represents geographical proximity alone and serves as the wind-independent baseline used throughout the ablation study.

\paragraph{Dynamic wind-directed graph}
To incorporate atmospheric transport, the local graph is modulated using the hourly ERA5 wind field. At each time step $t$, the local wind vector
$\mathbf w_i^t=(u_i^t,v_i^t)$
is projected onto the direction connecting station $i$ to each neighbouring station,
\begin{equation}
\cos\phi_{ij}^{t}
=
\frac{
\mathbf w_i^{t}\cdot\hat{\mathbf d}_{ij}
}{
\|\mathbf w_i^{t}\|
},
\label{eq:alignment}
\end{equation}
where $\phi_{ij}^{t}$ denotes the angle between the local wind direction and the edge joining stations $i$ and $j$. Positive values indicate downwind transport, whereas negative values correspond to neighbours located upwind.

The directed wind adjacency is then defined as
\begin{equation}
D_{ij}^{t}
=
\frac{
\mathrm{ReLU}\!\left(\cos\phi_{ij}^{t}\right)M_{ij}
}{
\sum_{j'}
\mathrm{ReLU}\!\left(\cos\phi_{ij'}^{t}\right)M_{ij'}
},
\label{eq:wind}
\end{equation}
which suppresses all upwind edges while normalising the remaining downwind connections into a probability distribution. Because the wind projection is evaluated independently at every source station, the resulting graph is generally asymmetric ($D_{ij}^{t}\neq D_{ji}^{t}$), thereby reflecting the directional nature of atmospheric transport.

\paragraph{Hybrid transport graph}
Although wind largely governs pollutant transport, relying exclusively on instantaneous wind directions may produce fragmented graphs during calm conditions. We therefore combine the dynamic wind graph with the static distance graph,
\begin{equation}
A_{ij}^{t}
=
\frac{
B_{ij}
+
\alpha D_{ij}^{t}
}{
\sum_{j'}
\left(
B_{ij'}
+
\alpha D_{ij'}^{t}
\right)
},
\qquad
\alpha\ge0,
\label{eq:hybrid}
\end{equation}
where $\alpha$ is a learnable coefficient controlling the relative contribution of wind-driven transport. This hybrid construction preserves stable geographical connectivity while continuously adapting the effective transport pathways to the prevailing meteorological conditions.

An important property of Eq.~\eqref{eq:hybrid} is that the adjacency matrix is reconstructed directly from the observed wind field at every input time step. Consequently, perturbing the wind vectors immediately alters the graph structure itself, providing the basis for the intervention experiments introduced in Section~\ref{sec:methods-int}.

\paragraph{Spatial message passing}
Given the hybrid graph, spatial information is propagated through $L$ graph message-passing layers. At layer $\ell$, the hidden representation of species $k$ at station $i$ is updated according to
\begin{equation}
\mathbf h_{i,k}^{(\ell+1)}
=
\mathrm{ReLU}
\left(
\mathbf W_s
\mathbf h_{i,k}^{(\ell)}
+
\mathbf W_m
\sum_j
A_{ji}^{t}
\mathbf h_{j,k}^{(\ell)}
\right),
\label{eq:mp}
\end{equation}
where $\mathbf W_s$ and $\mathbf W_m$ are learnable transformations for the local and aggregated representations, respectively. The second term aggregates information arriving from neighbouring stations according to the directed hybrid adjacency, allowing latent representations to evolve consistently with the inferred atmospheric transport pathways.

Throughout the experimental evaluation, the message-passing architecture remains unchanged while only the spatial representation is varied: the \texttt{none} configuration removes graph propagation entirely, \texttt{static} employs the distance-based graph of Eq.~\eqref{eq:base}, and \texttt{wind} uses the full hybrid graph of Eq.~\eqref{eq:hybrid}. This controlled design isolates the contribution of wind-aware spatial modelling from the remaining components of the forecasting framework.

\subsubsection{Cross-species coupling as inter-pollutant attention}\label{sec:cross}

The chemical coupling between PM\textsubscript{2.5} and O\textsubscript{3} is modelled as an explicit
attention operator between the species at each station, rather than being encoded in the loss (as
correlation-weighting) or in shared weights (as multi-task learning), so that one pollutant's
representation can attend to and update from the other. For the two
species at station $i$ with embeddings $\mathbf h_{i,1},\mathbf h_{i,2}\in\mathbb R^{d}$,
each species state $\mathbf h_{i,k}$ is first projected to a query $\mathbf q_{i,k}=\mathbf W_q\mathbf
h_{i,k}$, a key $\mathbf k_{i,k}=\mathbf W_k\mathbf h_{i,k}$ and a value $\mathbf v_{i,k}=\mathbf
W_v\mathbf h_{i,k}$ by learnable matrices $\mathbf W_q,\mathbf W_k,\mathbf W_v$ ($k\in\{1,2\}$ indexes
the two species). Unlike scaled dot-product attention, we use an \emph{additive (Bahdanau) compatibility}
with a learned projection $\boldsymbol\nu$, which we found more stable for the very small $K{=}2$
``sequence'' of species. Equation~\eqref{eq:compat} scores how strongly species $m$ should inform species
$k$:
\begin{equation}
\fitEq{e_{i,km}=\boldsymbol\nu^\top \tanh\!\big(\mathbf q_{i,k}+\mathbf k_{i,m}\big),}
\label{eq:compat}
\end{equation}
where $e_{i,km}$ is the compatibility logit and $\boldsymbol\nu$ a learned projection vector. We additionally
add a \emph{learnable, per-pair coupling-bias matrix} $C\in\mathbb R^{K\times K}$ to the
compatibility logits before the softmax. Equation~\eqref{eq:couple} then normalises these into
attention weights and updates each species residually with the attended value:
\begin{equation}
\fitEq{\mathbf h'_{i,k}=\mathbf h_{i,k}+\sum_{m}\frac{\exp\!\big(e_{i,km}+C_{km}\big)}{\sum_{m'}\exp\!\big(e_{i,km'}+C_{km'}\big)}\,\mathbf v_{i,m}.}
\label{eq:couple}
\end{equation}
Here $\pi_{i,km}$ is the attention weight (how much species $k$ draws on species $m$), $C\in\mathbb
R^{K\times K}$ the learnable coupling-bias matrix, and $\mathbf h'_{i,k}$ the chemically-updated state.
\emph{In words:} at each station the two pollutants hold a short two-way exchange: each looks at the other, decides how much to listen to it (the attention weight), and adds what it hears to its own state. The learnable bias $C$ is the model's standing sense of ``how much should ozone listen to particulates, and vice versa'', discovered from data.
Equations~\eqref{eq:compat}--\eqref{eq:couple}, with the query/key/value projections above, together
define a \emph{cross-species coupling operator}
$\Phi_C:\mathbb R^{K\times d}\!\to\!\mathbb R^{K\times d}$, mapping the stacked species states
$\mathbf H_i=[\mathbf h_{i,1};\mathbf h_{i,2}]$ at a station to their coupled counterparts
$\mathbf H'_i=\Phi_C(\mathbf H_i)$. We highlight four formal properties that distinguish this operator
from a generic attention block and make it the interrogable centre of the model.

\emph{(P1) Decomposition into a content term and a learned chemical prior.} The pre-softmax logit
$e_{i,km}+C_{km}$ separates additively into a \emph{content-dependent} score $e_{i,km}$
(Eq.~\ref{eq:compat}), which varies with the instantaneous state at station $i$, and a
\emph{content-independent} bias $C_{km}$, which does not. In the small-signal regime $e_{i,km}\!\to\!0$
(e.g.\ near-uniform states) the attention reduces to $\pi_{i,km}\to\mathrm{softmax}_m(C_{km})$, so
$C$ is exactly the model's \emph{prior} coupling in the absence of discriminative content: a directional,
learnable estimate of how strongly species $m$ drives species $k$, readable off the trained model
(Fig.~\ref{fig:coupling}).

\emph{(P2) Directed by construction; the asymmetry is a learnable degree of freedom.} Because $C$ is a
general $K\times K$ matrix, in general $C_{km}\neq C_{mk}$, and the operator is therefore
\emph{non-symmetric}: the influence O\textsubscript{3}$\leftarrow$PM\textsubscript{2.5}
($C_{\mathrm{O_3},\mathrm{PM}}$) and PM\textsubscript{2.5}$\leftarrow$O\textsubscript{3}
($C_{\mathrm{PM},\mathrm{O_3}}$) are independent parameters. This is deliberate and physically necessary:
shared-precursor photochemistry is not reciprocal, and \S\ref{sec:xai} shows the trained model learns a
markedly asymmetric $C$ (dominant O\textsubscript{3}$\leftarrow$PM\textsubscript{2.5}). A symmetric
coupling---as implied by a correlation weight, which is symmetric by definition---cannot represent this.

\emph{(P3) A well-defined knock-out limit.} The intervention of \S\ref{sec:interv} is not an ad-hoc
edit but a limit of the same operator. Writing $C(\gamma)$ for the coupling with off-diagonal entries
scaled toward $-\infty$, $C_{km}(\gamma)=C_{km}-\gamma\,(1-\delta_{km})$, we have
\begin{align}
\lim_{\gamma\to\infty}\pi_{i,km}(\gamma)&=\delta_{km},\nonumber\\[2pt]
\text{hence}\quad
\lim_{\gamma\to\infty}\Phi_{C(\gamma)}(\mathbf H_i)&=\mathbf H_i+\mathrm{diag\text{-}update},
\label{eq:knockout}
\end{align}
i.e.\ each species attends only to itself and the inter-species pathway vanishes while every other weight
in the network is untouched. The knock-out is thus a \emph{principled counterfactual}
$\Phi_C\!\to\!\Phi_{C(\infty)}$ on a single, isolable component---which is exactly what licenses reading
its effect as the coupling's interventional contribution to the forecast.

\emph{(P4) Permutation-consistent and residual.} $\Phi_C$ is equivariant under relabelling of the two
species (permuting rows/columns of $C$ permutes the outputs identically), so no species is privileged by
construction; and the residual form $\mathbf h'_{i,k}=\mathbf h_{i,k}+\sum_m\pi_{i,km}\mathbf v_{i,m}$
guarantees the coupling can only \emph{add} information, recovering the uncoupled model exactly when the
attended value is zero, which keeps the ablation ladder of \S\ref{sec:results} clean.

Together, (P1)--(P4) make the coupling both \emph{interpretable} and \emph{interrogable}. Realising PM\textsubscript{2.5}--O\textsubscript{3} coupling as
such an explicit operator---rather than as a symmetric loss term or an entangled shared
representation---is not standard in the joint-forecasting literature.

\subsubsection{Temporal model and physics-informed objective}\label{sec:physloss}

The per-$(i,k)$ sequence of spatially- and chemically-coupled hidden states is fed to a shared gated
recurrent unit (GRU) over the $T_{\text{in}}$-step input history; Eq.~\eqref{eq:temporal} summarises the
temporal encoding and linear decoding:
\begin{align}
\{\mathbf h^{(L),t}_{i,k}\}_{t=1}^{T_{\text{in}}}&\xrightarrow{\ \text{GRU}\ }
\mathbf z_{i,k}\in\mathbb R^{d_h},\nonumber\\[2pt]
\hat X^{\,t+1:t+\tau}_{i,k}&=\mathbf W_o\,\mathbf z_{i,k}+\mathbf b_o.
\label{eq:temporal}
\end{align}
Here $\mathbf z_{i,k}$ is the GRU's final hidden state for species $k$ at station $i$, and
$\mathbf W_o,\mathbf b_o$ are the decoder weight and bias producing the $\tau$-step forecast.
\emph{In words:} after the spatial and chemical mixing, a standard recurrent network reads the past day of each station's history and a linear layer turns its summary into the multi-step forecast for both pollutants.

Training minimises a supervised
data term plus three soft physical penalties, all evaluated in physical units
($C=\hat X\sigma+\mu$). Equation~\eqref{eq:loss} is the total objective:
\begin{equation}
\fitEq{\mathcal L=\underbrace{\mathcal L_{\text{data}}}_{\text{accuracy}}
+\beta_{\text{phys}}\,\mathcal L_{\text{adv}}
+\beta_{\text{neg}}\,\mathcal L_{\text{neg}}
+\beta_{\text{rad}}\,\mathcal L_{\text{rad}},}
\label{eq:loss}
\end{equation}
where $\mathcal L_{\text{data}}$ is the accuracy term and $\mathcal L_{\text{adv}},\mathcal
L_{\text{neg}},\mathcal L_{\text{rad}}$ are the three physical penalties, weighted by non-negative
coefficients $\beta_{\text{phys}},\beta_{\text{neg}},\beta_{\text{rad}}$.
\emph{In words:} the model is trained to be accurate first, then gently nudged by three physics penalties---respect transport, never predict a negative concentration, and keep ozone rising with sunlight---each with its own dial ($\beta$) setting how hard it is nudged.
The data term $\mathcal L_{\text{data}}$ is the standard mean-squared error on the $\tau$-step forecast,
averaged over all stations, species and horizon steps. The three physical penalties are as follows.
\begin{enumerate}[label=(\alph*),leftmargin=*]
\item \textbf{Advection--diffusion residual (transport law).} Each species obeys the
advection--diffusion equation $\partial_t C_k+\mathbf w\!\cdot\!\nabla C_k-\kappa\nabla^2 C_k=0$,
which we discretise on the station graph. Penalising the residual of a governing equation follows
the same principle as physics-informed learning \citep{raissi2019pinn,karniadakis2021piml}, but here
it acts only as a soft, graph-based regulariser on the forecast rather than as a collocation-based
solver of the underlying equation \citep{willard2022survey}. Concretely, we approximate the time derivative as
$\partial_t C\approx C^{t+1}-C^{t}$; \emph{advection} via a first-order upwind scheme on the
\emph{directed wind graph}, $\mathbf w\!\cdot\!\nabla C|_i\approx C_i-\sum_j A^t_{ji}C_j$ (local value
minus upwind-weighted inflow); and \emph{diffusion} via the graph Laplacian
$\nabla^2 C\approx-(\mathcal L C)$ with $\mathcal L=D-W$. The penalised residual is scale-free,
normalised by the mean concentration. Equation~\eqref{eq:advres} gives this penalty and its residual:
\begin{equation}
\fitEq{\mathcal L_{\text{adv}}=\frac{\Big\langle \big[\big(C^{t+1}_{i,k}-C^{t}_{i,k}\big)+\big(C^{t}_{i,k}-\!\sum_j A^t_{ji}C^t_{j,k}\big)-0.1\,(\mathcal L C^t)_{i,k}\big]^2\Big\rangle}{\langle C\rangle^2}.}
\label{eq:advres}
\end{equation}
Here $r^{t}_{i,k}$ is the discretised advection--diffusion residual (time-change $+$ upwind advection
$-$ diffusion), $\langle\cdot\rangle$ denotes averaging, $\langle C\rangle$ the mean concentration used
for scale-free normalisation, and $0.1$ the diffusion coefficient.
\emph{In words:} this penalty checks that, from one hour to the next, each station's change in concentration is consistent with what the wind carries in from upwind plus a little spreading---asking the forecast to obey the same transport bookkeeping a physical model would.
\item \textbf{Non-negativity.} A second penalty $\mathcal L_{\text{neg}}$ discourages physically
impossible negative concentrations by penalising the squared magnitude of any below-zero prediction
(via $\mathrm{ReLU}(-\hat C)$), scale-normalised by the mean absolute concentration.
\item \textbf{Ozone--radiation coupling (photochemistry).} Because ozone forms under sunlight, a third
penalty $\mathcal L_{\text{rad}}=\mathrm{ReLU}(-\rho)$ encourages a positive correlation $\rho$ between
predicted ozone and downward shortwave radiation (the \texttt{msdwswrf} field): it is zero when the two
co-vary correctly and positive only when the model gets the photochemical sign wrong.
\end{enumerate}

Their influence is evaluated rather than presumed. The sensitivity analysis over the physics-loss weights quantifies the accuracy--consistency trade-off, while the counterfactual interventions determine whether the encoded transport mechanism is genuinely used by the trained model.

\paragraph{Choice of fixed constants} Only $\beta_{\text{phys}}$ is subject to the dedicated sweep of
\S\ref{sec:results}; the diffusion coefficient in Eq.~\eqref{eq:advres} and the two remaining penalty
weights, $\beta_{\text{neg}}$ and $\beta_{\text{rad}}$, are fixed nominal values, motivated as follows.
The diffusion coefficient ($0.1$, in the standardised, scale-free units of Eq.~\eqref{eq:advres}) sets
the relative weight of the diffusive versus advective term in the transport residual; its role is to
express the qualitative shape of the advection--diffusion balance rather than to recover a
site-specific eddy-diffusivity value, and it is $\beta_{\text{phys}}$---not this internal coefficient---that
governs how strongly the resulting residual is enforced during training. $\beta_{\text{neg}}$ and
$\beta_{\text{rad}}$ are each set one to two orders of magnitude below the data term so that they act
only as guard-rails against physically impossible outputs (negative concentrations, sign-reversed
ozone--radiation correlation) without competing with $\mathcal L_{\text{data}}$ for capacity; both
penalties are zero whenever the corresponding physical condition already holds, so a well-fitted model
incurs no penalty from them regardless of the exact weight, which is why we excluded them from the
$\beta_{\text{phys}}$ sweep. This is a design choice rather than an empirically validated
optimum: a systematic sensitivity analysis over these constants is a natural extension we leave to future work.

\subsubsection{Counterfactual interventions}\label{sec:methods-int}

The trained model is frozen and probed one mechanism at a time.
\emph{Counterfactual wind rotation}: every wind vector is rotated by $180^\circ$ before each $A^t$ is
built (Eq.~\ref{eq:wind}), reversing all transport directions; we report the forecast shift
$\Delta_{\text{wind}}=\lVert\hat{\mathbf x}^{\text{rot}}-\hat{\mathbf x}\rVert$.
\emph{Cross-species knock-out}: the attended term in Eq.~\eqref{eq:couple} is removed ($C\!\to\!-\infty$
off-diagonal, i.e.\ no inter-species exchange) at inference, and the change in per-species error is
recorded. Effects are compared against seed-level variability from multi-seed retraining, and each
intervention is repeated in both regions.

\section{Experiments and Results}\label{sec:results}
The experimental evaluation addresses three complementary questions: (i) does ChemWind-GNN improve predictive performance over existing approaches; (ii) which architectural components are responsible for those improvements; and (iii) do the learned predictions genuinely rely on the physical and chemical mechanisms encoded in the model? We answer these questions through predictive benchmarking, ablation and sensitivity analyses, interpretability studies, and counterfactual interventions.

\subsection{Experimental setup}\label{sec:setup}
KnowAir-V2 with the $100$ densest stations per region; $T_{\text{in}}=24$ input steps; a
$\tau=12$-step ($12$-hour) forecast horizon for both species (the shorter-horizon study uses
$\tau=6$). We report RMSE, MAE, $R^2$, IoA, sMAPE and event-detection skill, with
physical-consistency diagnostics (relative transport residual, ozone--radiation error). An ablation
ladder isolates each component: a naive persistence forecast, a gradient-boosted tree (XGBoost),
recurrent sequence models (LSTM, GRU), a one-dimensional temporal convolutional network (CNN) applied
over the $T_{\text{in}}=24$-step input history, and graph models with the static distance graph and the
full wind-directed hybrid graph, up to the complete ChemWind-GNN. All learned baselines share the same
input features, forecast horizon and training protocol so that each rung differs from the previous one by
a single modelling component. Optimisation uses Adam with chronological early stopping.

\paragraph{Implementation details} The spatial graph uses a symmetric $k$-nearest-neighbour mask with
$k=8$, and the base-graph decay length $\lambda$ (Eq.~\ref{eq:base}) is set to the median $k$-NN edge
distance; the wind-term weight $\alpha$ (Eq.~\ref{eq:hybrid}) is initialised at $1.0$ and learned.
Station--species pairs are embedded into a $d=48$-dimensional space and refined by $L=2$ spatial
message-passing layers (Eq.~\ref{eq:mp}); the shared GRU has hidden dimension $d_h=96$, followed by a
linear decoder to the $\tau$-step horizon (Eq.~\ref{eq:temporal}). Training uses Adam with learning rate $3\times10^{-3}$,
batch size $32$, and up to $45$ epochs with early stopping (patience $7$) on the validation loss. The
non-negativity and ozone--radiation penalties use $\beta_{\text{neg}}=10^{-2}$ and
$\beta_{\text{rad}}=2\times10^{-3}$, and the transport weight $\beta_{\text{phys}}$ is selected from the
sweep in \S\ref{sec:pareto}. To ensure our findings reflect the model rather than a fortunate
initialisation, every reported configuration is trained with three independent random seeds
($\{0,1,2\}$) and we report the mean. Seed-to-seed variability of the full model is small: on the northern region the
transport model attains $\mathrm{RMSE}_{\mathrm{PM}_{2.5}}=20.21\pm0.10$,
$\mathrm{RMSE}_{\mathrm{O_3}}=22.70\pm0.29$ and $R^2_{\mathrm{O_3}}=0.824\pm0.004$ across seeds
(mean $\pm$ standard deviation). This sub-$0.3\,\mu$g\,m\textsuperscript{-3} noise floor is the
yardstick against which we judge every intervention: an effect is reported as real only when it
exceeds this seed-level variability by a clear margin.

\subsection{Evaluation metrics}\label{sec:metrics}
We evaluate with a comprehensive battery spanning accuracy, distributional fidelity, event skill, and
\emph{physics-informed} consistency. The standard metrics are summarised in Table~\ref{tab:metrics};
throughout, $\hat C$ is the prediction, $C$ the observation, $\bar C$ the observed mean, and
$\langle\cdot\rangle$ an average over all stations, horizons and test windows. We retain a full equation
only for the custom physical diagnostic, the \emph{relative transport residual} (below), since it is
specific to the proposed method.
\begin{table}[t]\centering
\caption{Standard evaluation metrics and their purpose. Event-skill scores use a high-PM\textsubscript{2.5}
threshold at the training $90$th percentile, with hits $h$, misses $m$ and false alarms $f$.}
\label{tab:metrics}
\setlength{\tabcolsep}{4pt}
\begin{tabular}{@{}lp{8cm}@{}}
\toprule
Metric & Purpose\\
\midrule
RMSE, MAE & Average forecast error magnitude (lower is better)\\
$R^2$ & Fraction of variance explained (higher is better)\\
IoA & Index of agreement; normalised error vs.\ dispersion\\
sMAPE\,\% & Scale-independent relative error\\
POD & Probability of detection, $h/(h{+}m)$\\
CSI & Critical success index, $h/(h{+}m{+}f)$\\
\bottomrule
\end{tabular}\end{table}

\paragraph{Physics-informed transport residual} The central physical diagnostic substitutes the
forecast into the discretised advection--diffusion operator and measures the unexplained remainder.
Equation~\eqref{eq:physresid} defines it, with $r^t_{i,k}$ the same transport residual as in
Eq.~\eqref{eq:advres} and $\langle|C|\rangle$ the mean absolute concentration:
\begin{equation}
\fitEq{\mathrm{PhysResid}\%= 100\,\frac{\Big\langle \big[(C^{t+1}\!-\!C^{t})+\big(C^{t}\!-\!\textstyle\sum_j A^t_{ji}C^t\big)-0.1\,\mathcal LC^t\big]^2\Big\rangle^{1/2}}{\langle|C|\rangle},}
\label{eq:physresid}
\end{equation}
and the \emph{ozone--radiation error}
$\mathrm{O_3rad}=\mathrm{ReLU}\!\big(-\mathrm{corr}(\hat C_{\mathrm{O_3}},S)\big)$, which is zero when
predicted ozone correctly co-varies with radiation $S$. We stress that $\mathrm{PhysResid}\%$ is a
\emph{relative} diagnostic against a first-order transport operator; it is informative for
\emph{comparing} models and weightings rather than as an absolute conservation measure.

\subsection{Main results}\label{sec:results-acc}
Table~\ref{tab:ladder} reports the full metric suite for ChemWind-GNN against a ladder of baselines on
the northern region, spanning a naive persistence forecast, a gradient-boosted tree (XGBoost), recurrent
sequence models (LSTM, GRU), a temporal convolutional network (CNN), and graph models with a static and
a wind-directed graph. ChemWind-GNN attains the best value on nearly every accuracy and event-skill
metric: it improves PM\textsubscript{2.5} RMSE to $20.23$ and O\textsubscript{3} RMSE to $22.53$, with
the highest $R^2$, POD and CSI, the highest IoA (tied with LSTM on O\textsubscript{3}), and the lowest
sMAPE of any model considered. Its systematic bias is low ($\mathrm{NMB}=6.2\%$), although the
near-unbiased persistence and CNN baselines are marginally lower on that single metric. The margin over
the best non-graph learner (CNN, $\mathrm{RMSE}_{\mathrm{PM}_{2.5}}=21.31$) confirms that resolving
spatial transport on a graph matters; the ablation below attributes the remaining gains to the two
mechanisms we isolate next.
These accuracy gains are statistically robust. One-sided Diebold--Mariano tests
(Harvey--Leybourne--Newbold corrected, $T=4664$ forecast origins) comparing squared forecast errors
against all seven baselines on both species (14 comparisons total) show that ChemWind-GNN forecasts
significantly better than every baseline on both PM\textsubscript{2.5} and O\textsubscript{3} (all
$p<2.3\times10^{-7}$).

\subsection{Ablation study}\label{sec:ablation}
Having established competitive accuracy, we decompose it to quantify the contribution of each
physically-motivated component using the same ladder (Table~\ref{tab:ladder}). Each added component
lowers error monotonically: moving from the best non-graph learner (CNN, $21.31$) to the static graph
($20.80$) cuts PM\textsubscript{2.5} RMSE (transport between stations matters); adding the wind direction
cuts it further to $20.61$ (\emph{directed} transport matters); and adding the cross-species
coupling---the full ChemWind-GNN ($20.23$)---delivers the remaining improvement, concentrated on ozone. This last step is the key
observation of the ablation: the coupling helps O\textsubscript{3} substantially more than
PM\textsubscript{2.5}, an asymmetry we return to through interpretability and
intervention. The ablation thus isolates \emph{where} each mechanism contributes,
not whether the model \emph{relies} on them, the question the interventions answer.
\begin{table}[t]\centering
\caption{ChemWind-GNN versus baselines, full metric suite (northern region, KnowAir-V2). Best value per
column in bold. sMAPE is reported for PM\textsubscript{2.5} only: as it divides by concentration, ozone's near-zero nighttime values inflate it into an unreliable measure of skill.}\label{tab:ladder}
\footnotesize
\setlength{\tabcolsep}{3.5pt}
\begin{tabular}{lccccccccc}
\toprule
Model & \makecell{RMSE\\PM\textsubscript{2.5}} & \makecell{RMSE\\O\textsubscript{3}} & \makecell{$R^2$\\PM\textsubscript{2.5}} & \makecell{$R^2$\\O\textsubscript{3}} & \makecell{IoA\\PM\textsubscript{2.5}} & \makecell{IoA\\O\textsubscript{3}} & \makecell{sMAPE\%\\PM\textsubscript{2.5}}  & POD & CSI \\
\midrule
Persistence  & 25.449 & 52.751 & 0.575 & 0.048 & 0.884 & 0.727 & 41.123  & 0.640 & 0.471 \\
XGBoost      & 21.822 & 23.624 & 0.687 & 0.809 & 0.905 & 0.945 & 37.813 &  0.625 & 0.494 \\
LSTM         & 21.669 & 23.042 & 0.692 & 0.818 & 0.906 & 0.950 & 39.777 &  0.624 & 0.505 \\
GRU          & 21.497 & 23.252 & 0.696 & 0.815 & 0.910 & 0.947 & 39.546 &  0.640 & 0.511 \\
CNN          & 21.305 & 23.482 & 0.702 & 0.811 & 0.910 & 0.946 & 37.236 &  0.633 & 0.500  \\
GNN-static   & 20.800 & 22.838 & 0.716 & 0.822 & 0.914 & 0.949 & 38.124 & 0.632 & 0.516 \\
Wind-GNN     & 20.605 & 23.136 & 0.721 & 0.817 & 0.915 & 0.947 & 38.175 & 0.634 & 0.516 \\
\textbf{ChemWind-GNN} & \textbf{20.228} & \textbf{22.531} & \textbf{0.731} & \textbf{0.826} & \textbf{0.921} & \textbf{0.950} & \textbf{36.218}  & \textbf{0.678} & \textbf{0.532} \\
\bottomrule
\end{tabular}\end{table}

\subsection{Two-region replication}\label{sec:tworegion}
To test that our findings are not an artefact of one dataset, we train and analyse the full model
independently in two contrasting regions that differ markedly in pollution climatology and meteorology:
a northern region (BTHSA) and the Yangtze River Delta (YRD). Table~\ref{tab:tworegion} reports the full model in both. PM\textsubscript{2.5} error is
considerably lower in YRD ($12.34$ vs.\ $20.23$), reflecting its lower particulate loadings, while ozone
error is comparable. The \emph{mechanistic} findings, however, replicate in both
regions: the learned coupling is asymmetric and dominated by the
O\textsubscript{3}$\leftarrow$PM\textsubscript{2.5} pathway in each, and both interventions
(\S\ref{sec:interv}) produce consistent, same-sign effects. The relative transport residual differs
between regions (and exceeds $100\%$ in YRD), which we report honestly: as a relative diagnostic against
a first-order operator, its absolute level depends on regional concentration scales and is not directly
comparable across regions---another reason we treat it as a comparative, within-region diagnostic.
\begin{table}[t]\centering
\caption{Full model in two contrasting regions (test set). The mechanistic findings---coupling
asymmetry and intervention effects---replicate across both.}
\label{tab:tworegion}
\setlength{\tabcolsep}{4pt}
\begin{tabular}{@{}p{6cm}cc@{}}\toprule
Quantity & \makecell{Northern\\(BTHSA)} & YRD\\\midrule
RMSE PM\textsubscript{2.5}            & 20.228 & 12.336\\
RMSE O\textsubscript{3}               & 22.531 & 22.888\\
$R^2$ PM\textsubscript{2.5}           & 0.731 & 0.682\\
$R^2$ O\textsubscript{3}              & 0.826 & 0.750\\
Coupling O\textsubscript{3}$\leftarrow$PM\textsubscript{2.5} & 2.039 & 2.169\\
Coupling PM\textsubscript{2.5}$\leftarrow$O\textsubscript{3} & 1.176 & 0.620\\
Chem.\ knock-out: $\Delta$RMSE O\textsubscript{3}  & $+1.943$ & $+1.436$\\
Chem.\ knock-out: $\Delta$RMSE PM\textsubscript{2.5}& $+2.831$ & $+4.054$\\
\bottomrule
\end{tabular}\end{table}

\subsection{Physical consistency is a controllable trade-off}\label{sec:pareto}
\begin{figure}[H]\centering\includegraphics[width=\linewidth,height=7cm,keepaspectratio]{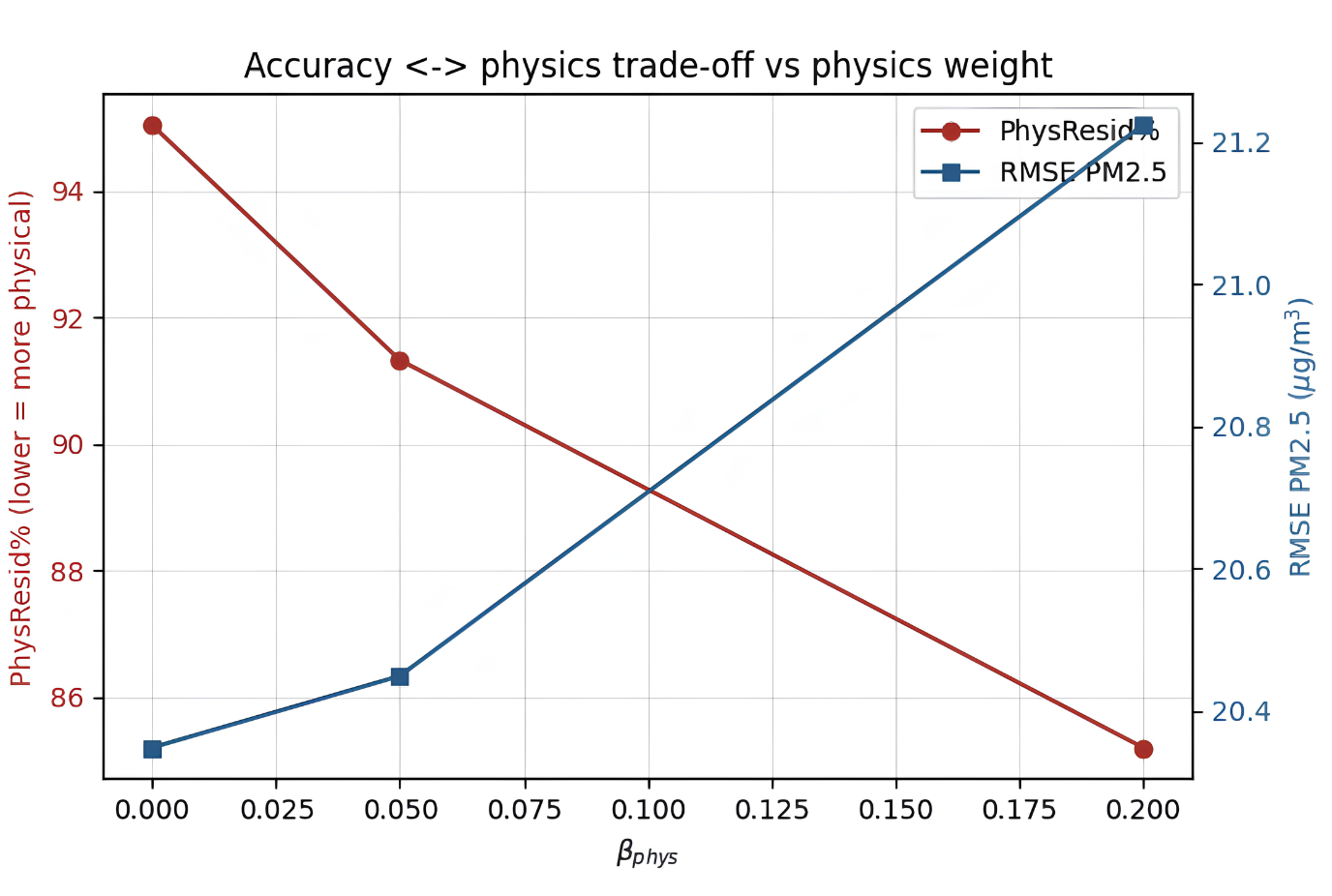}
\caption{Accuracy--physics trade-off. Left: RMSE vs.\ relative transport residual across
$\beta_{\text{phys}}$ (knee at $0.05$). Right: consistency diagnostics fall monotonically with
$\beta_{\text{phys}}$.}\label{fig:pareto}\end{figure}

Having shown that the mechanistic findings replicate across regions, we next examine whether the
strength of the physics-informed objective can itself be tuned, trading a small amount of accuracy for
greater physical consistency. Sweeping $\beta_{\text{phys}}$ traces a clean Pareto front (Fig.~\ref{fig:pareto}): from $0$ to $0.2$
the relative transport residual falls from $95.0\%$ to $85.2\%$ at a controllable accuracy cost; the knee at
$\beta_{\text{phys}}=0.05$ is adopted. We report the residual as \emph{relative}: it remains high absolutely because the
constraint is soft and real dynamics include unmodelled emissions and chemistry.

\subsection{Physics-informed interpretability}\label{sec:xai}
Having established that the model forecasts accurately, the remaining question is why: this section examines the
mechanisms behind that accuracy, using three observational tools: a read-out of the learned coupling matrix, and two attribution methods
(permutation importance and gradient saliency), which are correlational by nature and motivate but cannot
by themselves establish mechanism reliance---a role reserved for the interventions of \S\ref{sec:interv}.

\subsubsection{The learned cross-species coupling matrix}
\begin{figure}[H]\centering\includegraphics[width=\linewidth,height=7cm,keepaspectratio]{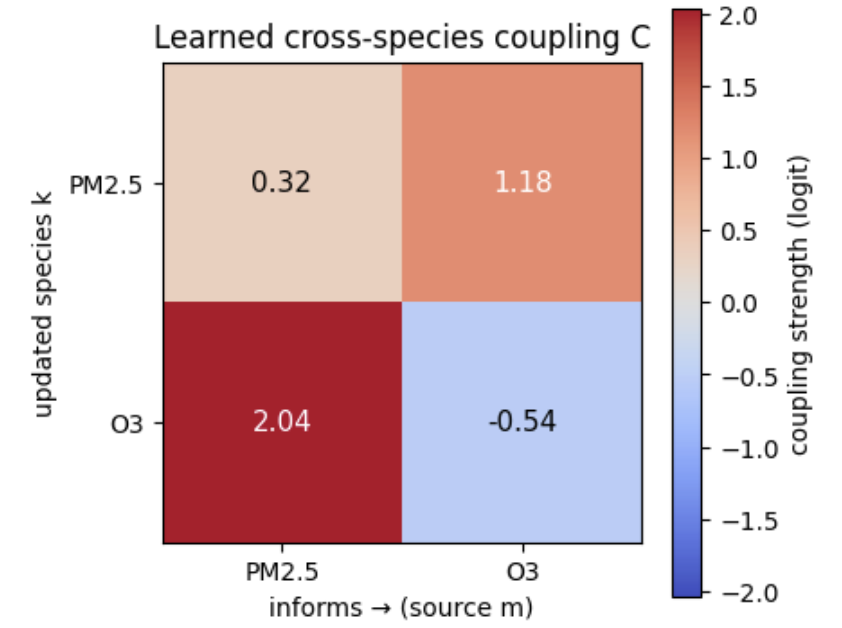}
\caption{Learned cross-species coupling matrix $C$ (BTHSA). Entry $(k,m)$ is how strongly species $m$
informs species $k$; the O\textsubscript{3}$\leftarrow$PM\textsubscript{2.5} link is strengthened.}
\label{fig:coupling}\end{figure}

The learned coupling $C$ (Fig.~\ref{fig:coupling}, shown for BTHSA) is asymmetric and chemically
sensible: in both regions the model strengthens the
O\textsubscript{3}$\leftarrow$PM\textsubscript{2.5} pathway (coupling $2.04$ in BTHSA and $2.17$ in YRD)
relative to the reverse ($1.18$ and $0.62$ respectively), consistent with shared-precursor photochemistry in which particulate
and ozone chemistry draw on common oxidants. Because $C$ is a parameter of an explicit operator rather
than an emergent correlation, this asymmetry is read directly from the trained model, and it predicts
\emph{which} species should degrade under the knock-out---a prediction the intervention then confirms
(\S\ref{sec:interv}).

\subsubsection{Attribution: permutation importance and gradient saliency}
\begin{figure}[H]\centering\includegraphics[width=\linewidth,height=7cm,keepaspectratio]{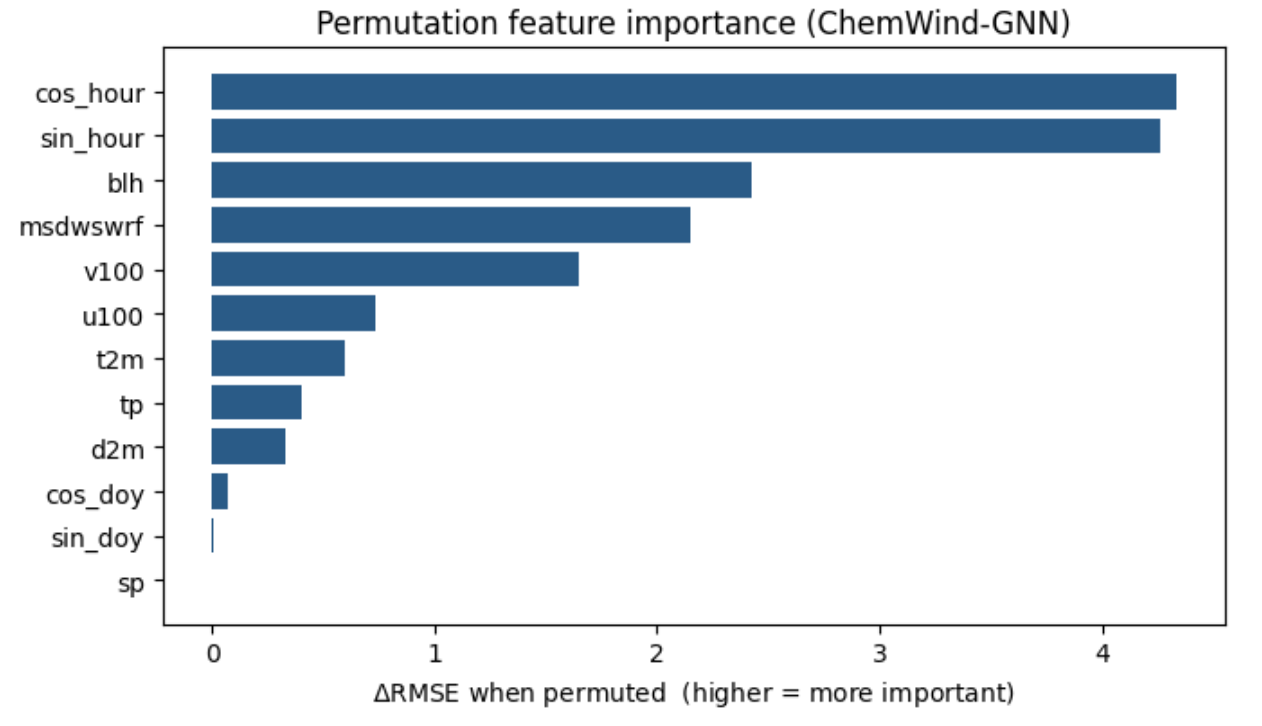}
\caption{Permutation feature importance ($\Delta$RMSE when each input is shuffled): time-of-day encodings dominate and the wind components rank only mid-pack.}
\label{fig:perm}\end{figure}

The coupling matrix indicates which pathway the model has learned; the two standard observational
attribution tools---permutation importance and gradient saliency---instead ask which inputs it
actually leans on.
\emph{Permutation importance} (Fig.~\ref{fig:perm}) ranks each input by the rise in RMSE when its values
are shuffled across the test set, breaking its association with the target while leaving all other inputs
intact. The ranking is revealing: the cyclic time-of-day encodings ($\cos$/$\sin$ hour) dominate by a
wide margin, followed by boundary-layer height and shortwave radiation, with the $100$\,m wind components
($u100,v100$) sitting only in the middle of the pack. Read naively, this plot would suggest the model is
largely a diurnal-cycle learner that makes only modest use of wind---the strong diurnal ozone cycle
is simply the single most shuffleable source of variance, so scrambling it hurts
accuracy most. \emph{Gradient saliency}, the mean absolute gradient of the
forecast with respect to each past hour, tells a complementary temporal story: influence is concentrated
almost entirely in the final few hours of the $24$-hour history and decays to near zero beyond
$\sim$$5$\,h, confirming the model is dominated by recent state.
In particular, the permutation ranking would
\emph{understate} the wind if taken at face value, because a low shuffling-importance is not the same as a
low true dependence (wind enters indirectly, through the geometry of the graph, in a way that per-feature
shuffling cannot isolate). This is exactly the gap the next section closes: under intervention
(\S\ref{sec:windrot}, \S\ref{sec:interv}) the wind proves load-bearing \emph{despite} its middling
permutation rank, as does the chemistry.

\subsection{Interventional anatomy: counterfactual interventions}\label{sec:interv}
Establishing whether the forecast actually depends on a mechanism requires manipulating it directly,
which the following interventions do.

\subsubsection{Intervention 1: counterfactual wind rotation}\label{sec:windrot}
\begin{figure}[H]\centering\includegraphics[width=\linewidth,height=7cm,keepaspectratio]{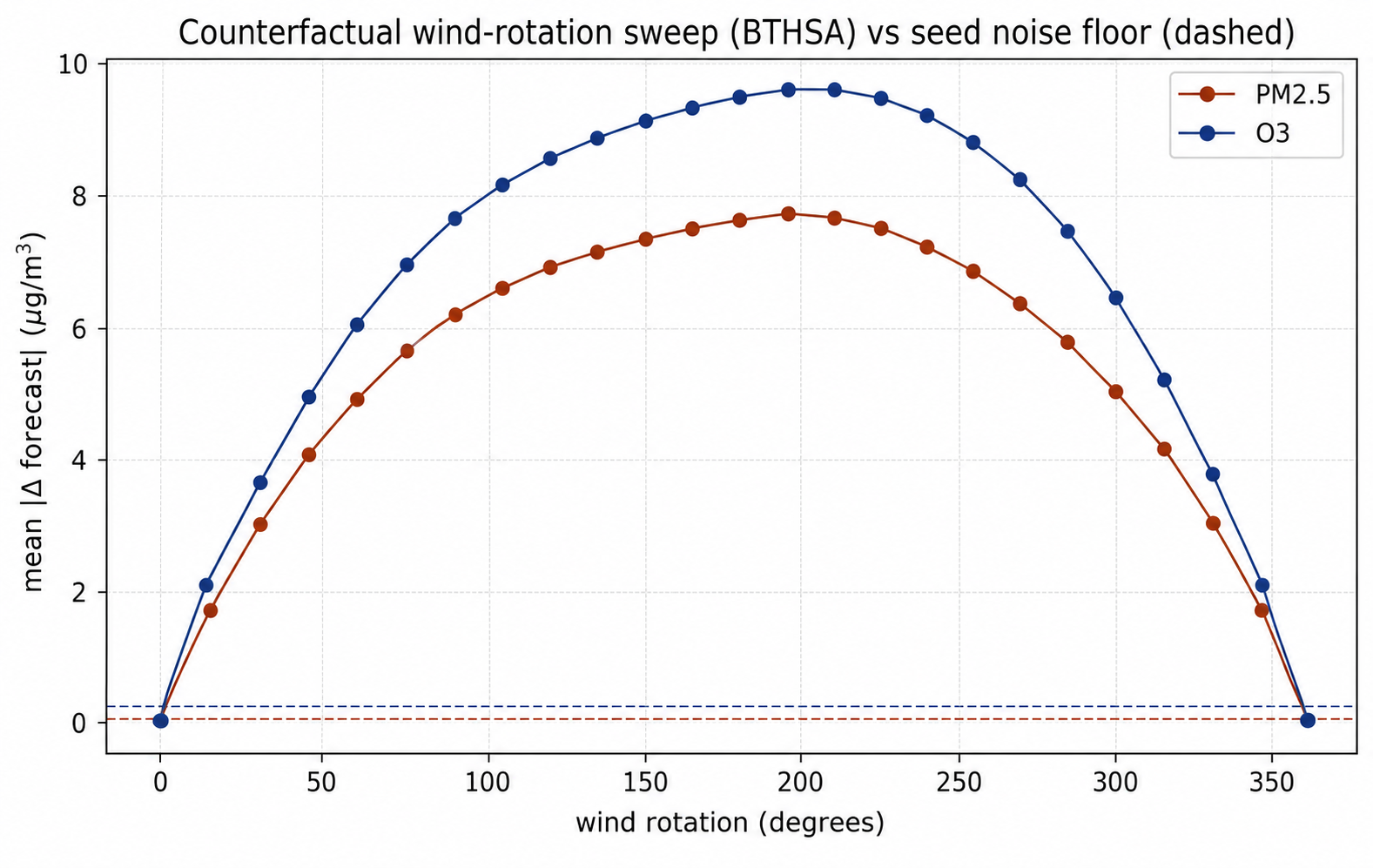}
\caption{Counterfactual wind-rotation sweep (BTHSA): mean $|\Delta\text{forecast}|$ versus rotation
angle $\theta$, against the dashed seed-noise floors.}\label{fig:windrot-bthsa}\end{figure}

\begin{figure}[H]\centering\includegraphics[width=\linewidth,height=7cm,keepaspectratio]{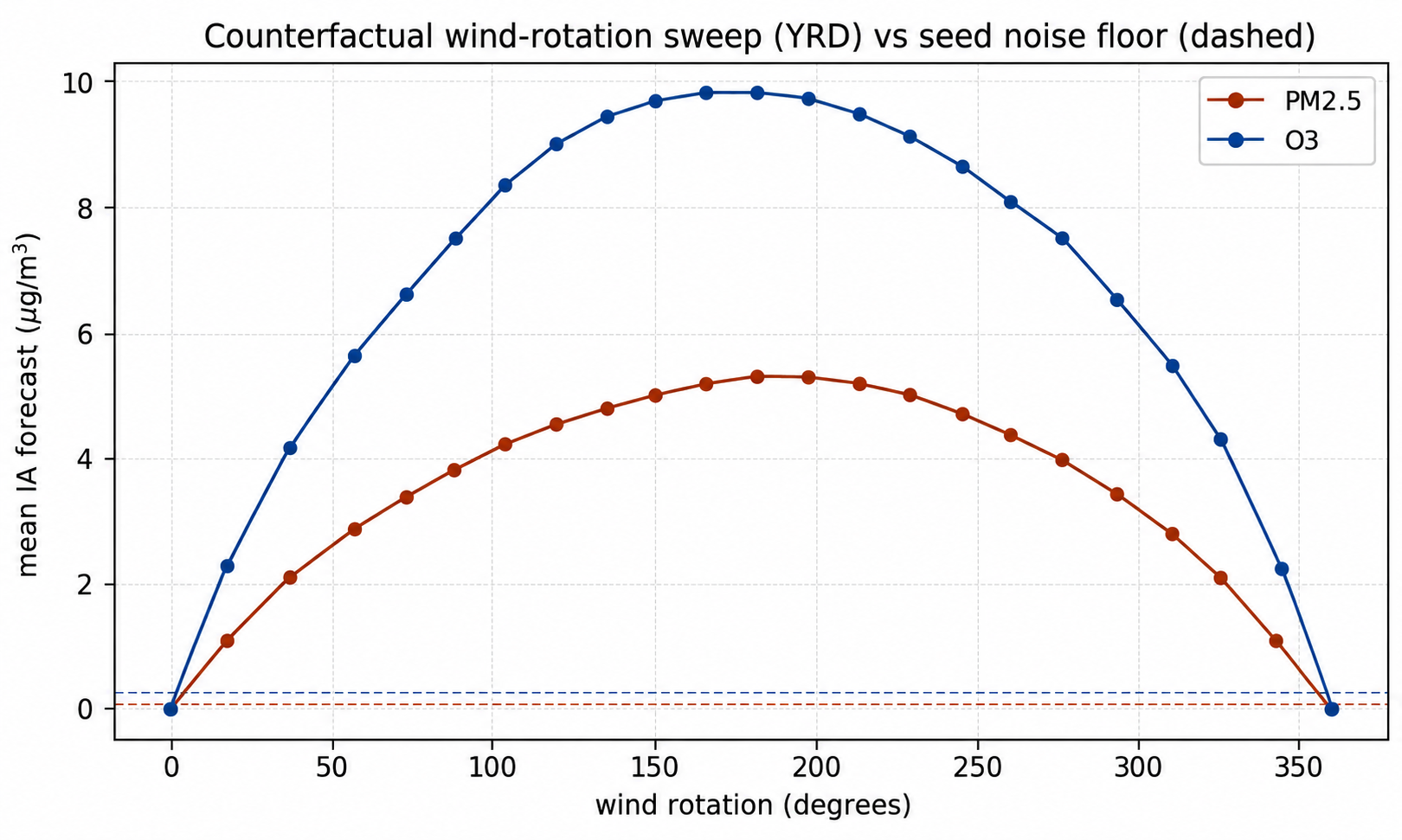}
\caption{Counterfactual wind-rotation sweep, YRD: the single-peaked,
zero-at-full-circle behaviour replicates in this contrasting region.}\label{fig:windrot-yrd}\end{figure}

Rather than a single perturbation, we probe the wind mechanism with a full \emph{dose--response sweep}:
we rotate every wind vector by an angle $\theta\in\{0^\circ,15^\circ,\dots,360^\circ\}$ before each
adjacency $A^t$ is rebuilt (Eq.~\ref{eq:wind}) and record the mean absolute forecast shift
$\Delta_{\text{wind}}(\theta)=\langle|\hat{\mathbf x}^{\theta}-\hat{\mathbf x}^{0}|\rangle$ at the
prediction horizon. This turns a binary test (``does the forecast change?'') into a graded one (``does
the forecast change \emph{in proportion} to how much transport we corrupt?''), which is a far stronger
form of interventional evidence: a smooth, monotone, single-peaked response to a graded intervention is exactly
the signature of a genuine dependence rather than an incidental sensitivity.
Figures~\ref{fig:windrot-bthsa} and~\ref{fig:windrot-yrd} show the sweep for the two regions, which we
read layer by layer.

\paragraph{The control points ($0^\circ$ and $360^\circ$): exact invariance}
The $0^\circ$ and $360^\circ$ rotations yield an identical forecast shift of $0.000000\,\mu\mathrm{g}\,\mathrm{m}^{-3}$, confirming that a complete rotation is a true identity transformation. This validates the intervention implementation and indicates that the non-zero responses at intermediate angles arise from the intended perturbation rather than numerical artefacts.

\paragraph{The rise phase ($15^\circ$--$90^\circ$): sensitivity begins immediately} The forecast
responds well before a full reversal: at only $15^\circ$ of deflection the PM\textsubscript{2.5}
shift is already $1.67\,\mu$g\,m\textsuperscript{-3}---roughly $17\times$ the seed-noise floor. This
sensitivity to \emph{modest} deflection rules out any brittle, all-or-nothing artefact occurring only at
exactly $180^\circ$.

\paragraph{The plateau ($165^\circ$--$225^\circ$): a broad maximum around $180^\circ$}
The response exhibits a broad plateau rather than a sharp peak. In BTHSA, the PM\textsubscript{2.5} forecast shift varies only marginally between $165^\circ$ and $225^\circ$ (7.55--7.75~$\mu$g\,m\textsuperscript{-3}), demonstrating that near-opposite wind directions produce essentially the same response. The $180^\circ$ reversal therefore represents a robust worst-case perturbation rather than a finely tuned operating point.

\paragraph{The fall phase ($225^\circ$--$360^\circ$): a symmetric return to baseline}
Beyond the plateau, the forecast shift decreases smoothly to zero as the original wind direction is restored. This near-symmetric decline indicates that the response depends primarily on the angular deviation from the true wind direction rather than on the presence of a perturbation itself.

\paragraph{Ozone is more sensitive than PM\textsubscript{2.5}, reflecting interacting transport and chemistry}
Contrary to the expectation that directly advected PM\textsubscript{2.5} would be more sensitive to wind perturbations, O\textsubscript{3} exhibits the larger response at every rotation angle (peak shift: $9.62$ vs.\ $7.75~\mu$g\,m\textsuperscript{-3} in BTHSA), and the difference remains after normalisation by each species' RMSE ($\approx0.42$ vs.\ $0.38$). This behaviour is consistent with the model architecture: ozone is influenced both through its own wind-directed message passing and indirectly through the learned PM\textsubscript{2.5}$\rightarrow$O\textsubscript{3} coupling, which dominates the coupling matrix ($C=2.04$; \S\ref{sec:xai}). Consequently, perturbing the wind affects ozone through two interacting pathways rather than one. The same pattern is observed in YRD, where ozone again exhibits the larger response and the dominant coupling remains PM\textsubscript{2.5}$\rightarrow$O\textsubscript{3}, suggesting that this behaviour reflects the proposed modelling framework rather than a region-specific characteristic.

\begin{figure}[H]\centering\includegraphics[width=\linewidth,height=7cm,keepaspectratio]{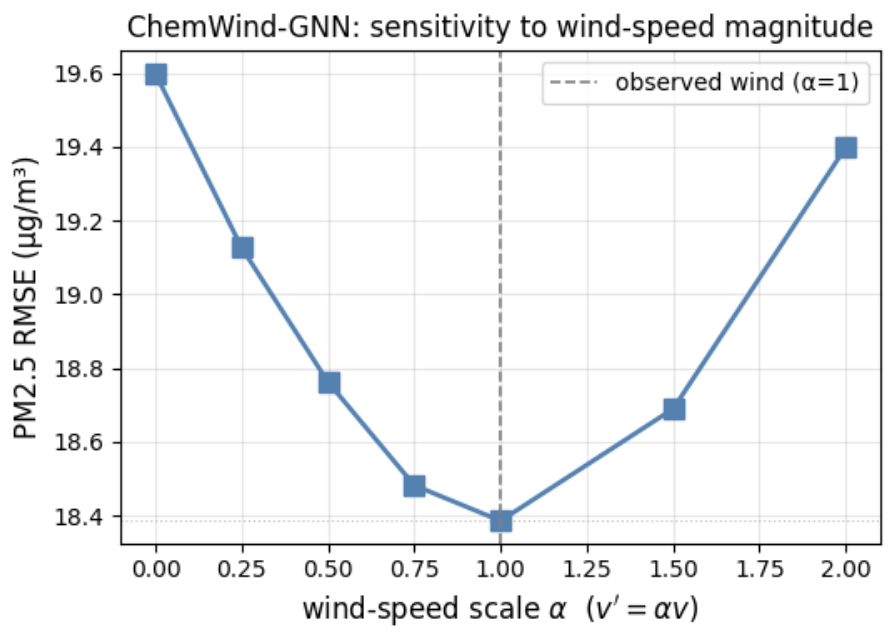}
\caption{Sensitivity to wind-speed magnitude (frozen model, no retraining): PM\textsubscript{2.5} RMSE
versus wind-speed scale $\alpha$ ($v'=\alpha v$), with $\alpha=1$ the observed wind
(dashed line).}\label{fig:windspeed}\end{figure}

\paragraph{A complementary check: wind-speed magnitude} The rotation sweep perturbs wind
\emph{direction}; as a complementary robustness check we instead scale the wind \emph{speed} by a
factor $\alpha$ (with $v'=\alpha v$) on the frozen model, again without retraining, sweeping
$\alpha\in\{0,0.25,0.5,0.75,1,1.5,2\}$ (Fig.~\ref{fig:windspeed}). Forecast error is minimised almost
exactly at the true observed wind speed ($\alpha=1$) and rises smoothly and monotonically as the wind is
scaled away from it in either direction, tracing the same U-shaped, single-minimum signature already
established for wind \emph{direction} in Fig.~\ref{fig:windrot-bthsa}. At $\alpha=0$ (wind removed
entirely) PM\textsubscript{2.5} RMSE rises by $6.6\%$; at $\alpha=2$ (wind doubled) it rises by a
comparable $5.5\%$; and the effect is already detectable at a much milder perturbation,
$\alpha=1.5$, where RMSE rises by $1.7\%$. The increase in RMSE induced by perturbing wind speed
(approximately $1.0$--$1.2\,\mu$g\,m\textsuperscript{-3} across this sweep) exceeds the observed
seed-to-seed variability ($0.10\,\mu$g\,m\textsuperscript{-3}) by roughly an order of magnitude,
indicating that the effect reflects a genuine dependence of the learned transport mechanism rather than
optimisation noise. Because the wind graph
itself depends only on direction, this magnitude sensitivity can enter only through the wind speed the
model reads as an input feature, indicating that the model has learned to use \emph{how fast} the wind
blows and not merely \emph{where} it blows---the response a physically grounded transport model should show.

\subsubsection{Intervention 2: cross-species coupling knock-out}
\begin{figure}[H]\centering\includegraphics[width=\linewidth,height=7cm,keepaspectratio]{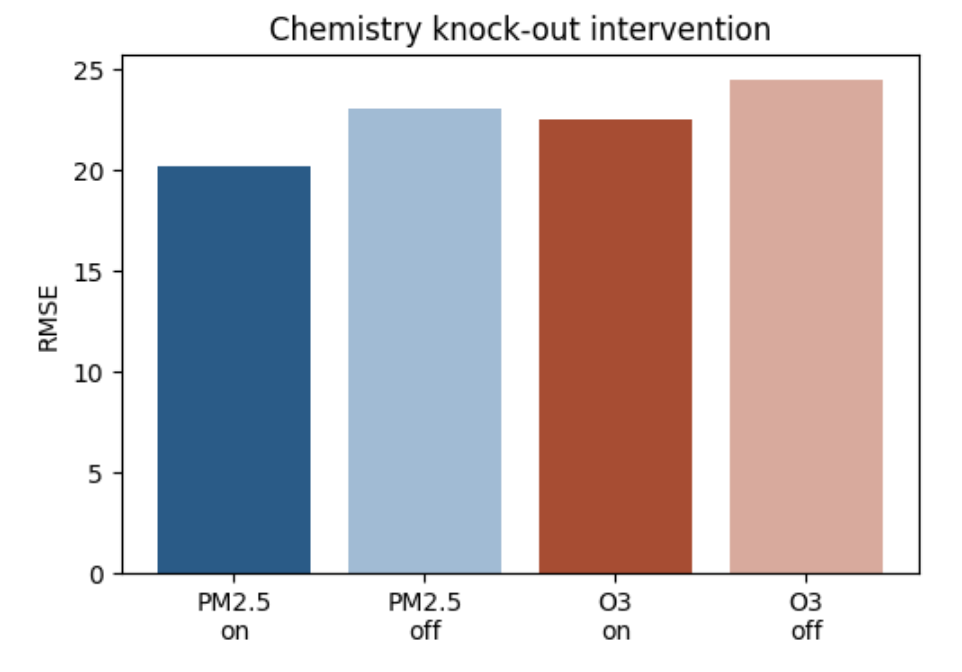}
\caption{Cross-species knock-out (BTHSA): per-species test RMSE with the coupling operator active
(\emph{on}) versus disabled (\emph{off}); both species degrade when the coupling is removed.}\label{fig:knockout}\end{figure}

\begin{figure}[H]\centering\includegraphics[width=\linewidth,height=7cm,keepaspectratio]{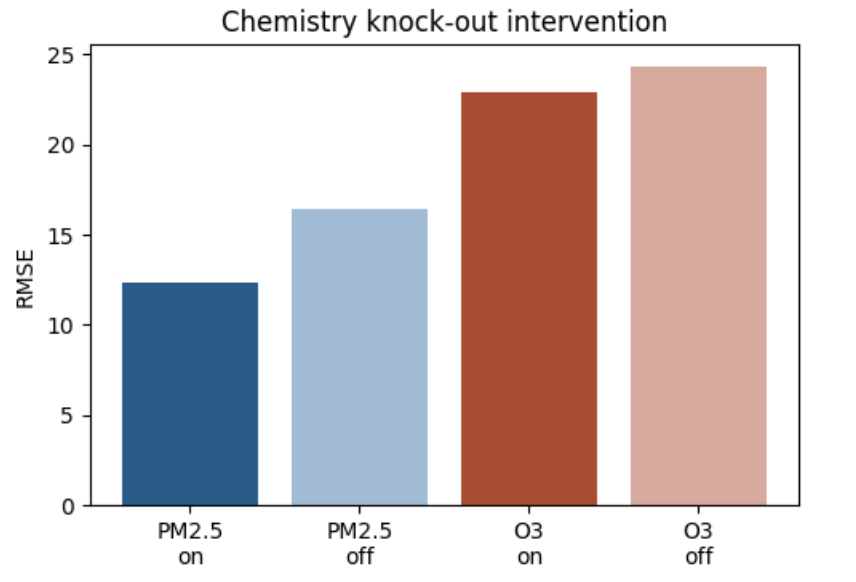}
\caption{Cross-species knock-out (YRD): per-species test RMSE with the coupling operator active
(\emph{on}) versus disabled (\emph{off}); the same intervention in a contrasting region.}\label{fig:knockout-yrd}\end{figure}

Having shown that the wind mechanism is load-bearing, we apply the same logic to the second explicit
operator, the cross-species coupling. Disabling the coupling operator (Eq.~\ref{eq:couple}) at inference degrades ozone in both regions with
consistent sign and magnitude (in YRD, RMSE O\textsubscript{3} $+1.44$ and PM\textsubscript{2.5}
$+4.05$ when chemistry is removed; the northern region shows the same direction, with $\Delta$RMSE O\textsubscript{3}$=+1.94$ and PM\textsubscript{2.5}$=+2.83$; Fig.~\ref{fig:knockout}; both regions summarised in Table~\ref{tab:tworegion} and shown per-region in
Figs.~\ref{fig:knockout} and~\ref{fig:knockout-yrd}). In YRD the model's joint error rises from
$(12.34,\,22.89)$ to $(16.39,\,24.33)$, and in BTHSA from $(20.23,\,22.53)$ to $(23.06,\,24.47)$, for
$(\mathrm{PM}_{2.5},\mathrm{O_3})$ when the coupling is removed.
Because the degradation appears precisely when---and only when---the coupling is removed, the
cross-species attention is demonstrably load-bearing for part of the joint forecast skill under
intervention, not a passive correlate. Moreover the species that degrades, and the asymmetry of the effect, match the learned
coupling matrix $C$ (\S\ref{sec:xai}): the interpretable read-out and the interventional consequence
agree, closing the loop between what the model \emph{appears} to have learned and what it \emph{uses}.

\paragraph{Why the two regions react differently: a climatological reading} The interventions
replicate in sign across both regions, but their \emph{magnitudes} differ in a way that is physically
informative rather than incidental; we read these differences against the distinct
pollution climatologies of the two domains. The northern region (BTHSA) is a
winter-PM\textsubscript{2.5}-dominated basin: cold-season heating emissions, frequent shallow
boundary layers, and stagnation under stable synoptic conditions produce severe secondary-aerosol
episodes in which particulate and oxidant chemistry are tightly interlocked, so that both directions
of the PM\textsubscript{2.5}--O\textsubscript{3} link carry information. The Yangtze River Delta
(YRD), by contrast, is a warmer, more humid, photochemically active coastal region with markedly
lower particulate loadings (mean PM\textsubscript{2.5} roughly $40\%$ lower here, consistent with the
$12.34$ vs.\ $20.23\,\mu$g\,m\textsuperscript{-3} RMSE gap of Table~\ref{tab:tworegion}) and a
summer-ozone-dominated regime driven by strong radiation and abundant precursors. Three observations
in our results track these contrasts directly. \emph{First}, the learned reverse coupling
PM\textsubscript{2.5}$\leftarrow$O\textsubscript{3} is much weaker in YRD than in BTHSA ($0.62$ vs.\
$1.18$), whereas the forward pathway O\textsubscript{3}$\leftarrow$PM\textsubscript{2.5} is comparably
strong in both ($2.17$ vs.\ $2.04$): in the oxidant-rich delta the model learns that ozone tells it
relatively little \emph{extra} about particulate matter beyond what radiation and precursors already
supply, while in the stagnation-prone north the two species remain mutually informative.
\emph{Second}, and consistent with this, removing the coupling costs YRD more on
\emph{PM\textsubscript{2.5}} ($\Delta$RMSE $+4.05$ vs.\ $+2.83$ in BTHSA): with lower and more
spatially uniform particulate loadings, YRD's PM\textsubscript{2.5} forecast has less self-similar
history to lean on and draws proportionally more on the chemically-coupled oxidant signal, so
severing that signal hurts more. \emph{Third}, the ozone cost of the knock-out is instead slightly
larger in the north ($\Delta$RMSE O\textsubscript{3} $+1.94$ vs.\ $+1.44$), where wintertime ozone is
comparatively suppressed and titrated and the model relies more heavily on the particulate channel to
reconstruct it, than in the radiation-saturated delta where ozone is well constrained by its own
photochemical drivers. The picture that emerges is coherent: the \emph{same} architecture, applied to
two regimes---a stagnation-driven, PM-dominated northern basin and a radiation-driven,
ozone-dominated coastal delta---redistributes its reliance on the cross-species coupling in exactly
the direction the underlying atmospheric chemistry would predict. That the intervention magnitudes
shift with climatology, while the sign and the dominant O\textsubscript{3}$\leftarrow$PM\textsubscript{2.5}
direction remain stable, is stronger evidence for a genuinely mechanistic---rather than
dataset-specific---coupling than uniform effects across regions would have been.

\subsubsection{What the interventional anatomy establishes}
Taken together, the two interventions constitute an interventional anatomy of the model: the
joint PM\textsubscript{2.5}--O\textsubscript{3} forecast is driven by \emph{both} wind-resolved
transport and explicit cross-species chemistry, with effects that exceed seed noise by one to two orders
of magnitude, replicate across two contrasting regions, and agree with the interpretable coupling matrix
in both species and regions.

\subsection{Discussion}\label{sec:discussion}
Our results argue for a shift in how physics-informed air-quality models are validated---from observational evidence (accuracy, attention, and feature importance) toward interventional evidence through counterfactual manipulation of encoded mechanisms. The two gaps identified in \S\ref{sec:intro} are addressed together: keeping transport and chemistry as explicit, modular operators (\S\ref{sec:methods}) makes the model interrogable, while the interventions in \S\ref{sec:interv} turn this interrogability into evidence that the learned representations behave consistently with expected atmospheric transport and chemical interactions under controlled perturbation. This evidence concerns the trained model's behaviour, not causal inference about the atmosphere. Relative to AirPCM's causal-masked attention \citep{lu2025airpcm}, our protocol tests dependence rather than association; relative to single-pollutant wind-graph models \citep{zhou2021ddstgcn,wang2024wddstg}, it adds explicit and tested chemistry; and relative to loss-coupled joint models \citep{li2023knowledge,ren2025convtrans}, it makes the coupling an explicit operator whose interventional role can be measured. For operational environmental forecasting---where forecasts inform public-health and policy decisions---a model whose predictions demonstrably rely on physically motivated mechanisms may provide greater confidence than one evaluated solely by predictive accuracy.

More broadly, this work contributes to the growing integration of domain knowledge with machine learning for environmental forecasting \citep{karniadakis2021piml,willard2022survey}. By coupling an explicit transport graph and cross-species chemistry with data-driven temporal learning, ChemWind-GNN retains the predictive performance and computational efficiency of data-driven forecasting while adding physical structure that makes its behaviour interpretable and, through intervention, testable.

These findings should nevertheless be interpreted in light of some limitations. First, the proposed interventions quantify mechanism reliance \emph{within the trained model} rather than causal relationships in the atmosphere. The reported intervention effects should therefore be interpreted as evidence that the model depends on its encoded wind and chemical mechanisms, not as estimates of real-world causal effects. Second, the physics-informed objective incorporates simplified transport and photochemical constraints that act as soft regularizers rather than a complete atmospheric chemistry model. While these constraints encourage physically consistent predictions, they do not enforce the governing equations exactly. Third, the framework focuses on the joint forecasting of PM\textsubscript{2.5} and O\textsubscript{3} and is evaluated on two regions of the KnowAir-V2 benchmark. Future work should extend the explicit coupling mechanism to additional reactive pollutants, evaluate the framework across more diverse geographical settings, and incorporate richer atmospheric chemistry or hard-constrained physical formulations. More broadly, the proposed intervention methodology could serve as a common protocol for systematically comparing the faithfulness of different physics-aware air-quality forecasting models.

\section{Conclusion}\label{sec:conclusion}
We presented ChemWind-GNN, a physics-informed graph network for joint PM$_{2.5}$--O$_{3}$ forecasting, and used its explicit, modular design to give an interventional anatomy of the trained model: two counterfactual interventions---wind rotation and cross-species knock-out, replicated across two regions and calibrated against noise---provide evidence that the forecast responds to wind transport and chemical coupling in ways consistent with atmospheric expectations, and the interventional outcomes agree with the interpretable coupling matrix. We contend that intervention, not accuracy or attention alone, is what reveals whether a physics-informed environmental model behaves for the right reasons, and we hope this protocol is adopted as a routine, low-cost complement to predictive benchmarking.

A natural extension is to investigate richer intervention strategies that probe additional learned mechanisms, extend the explicit coupling framework to larger atmospheric chemical systems involving NO$_x$, SO$_2$, CO, and other reactive species, and evaluate the proposed intervention protocol across a broader range of physics-informed forecasting architectures.

\section*{Data Availability}
The data used in this study are publicly available from the KnowAir-V2 dataset on Zenodo: \url{https://doi.org/10.5281/zenodo.15614907}

\end{document}